%% file: main.tex
\documentclass[10pt,twocolumn,letterpaper]{article}

\usepackage[pagenumbers]{cvpr}      


\usepackage{amsmath}
\usepackage{listings}
\usepackage{textcomp}
\usepackage{tcolorbox}
\tcbuselibrary{breakable,skins}

\newtcolorbox{InspectionPrompt}[3][]{
  enhanced jigsaw,breakable,sharp corners,width=\linewidth,
  colback=white,colframe=black,colbacktitle=white,coltitle=black,coltext=black,
  boxrule=.5pt,titlerule=.35pt,boxsep=0pt,left=6pt,right=6pt,
  top=3pt,bottom=3pt,toptitle=3pt,bottomtitle=3pt,
  before skip=5pt,after skip=3pt,pad at break*=2pt,
  fonttitle=\normalfont\bfseries\small,
  title={Case #2\enspace\textbar\enspace #3},
  title after break={Case #2\enspace\textbar\enspace #3\enspace\textit{(continued)}},#1
}

\newcommand{\CaseRecord}[1]{%
  \par\begingroup
  \normalfont\fontsize{9}{10.5}\selectfont\raggedright
  \setlength{\parskip}{0.7pt}%
  \setlength{\parindent}{0pt}%
  \noindent #1\par
  \endgroup
}

\lstdefinestyle{InspectionPayload}{
  basicstyle=\normalfont\fontencoding{T1}\ttfamily\fontsize{8}{9.5}\selectfont,
  aboveskip=1pt,belowskip=1pt,breaklines=true,breakatwhitespace=false,
  breakautoindent=true,breakindent=0pt,showstringspaces=false,
  columns=fullflexible,keepspaces=true,upquote=true
}

\definecolor{TaskGroupBlue}{RGB}{47,74,95}

\newcommand{\CompactTaskTableSetup}{%
  \footnotesize
  \setlength{\tabcolsep}{2.5pt}%
  \renewcommand{\arraystretch}{1.0}%
}

\newcommand{\TaskTableHeader}{%
  \toprule
  & \multicolumn{6}{c}{\textbf{Detection performance}}
  & \multicolumn{3}{c}{\textbf{Selective decisions}} \\
  \cmidrule(lr){2-7}\cmidrule(l){8-10}
  \textbf{Task}
  & ACC & Recall & Precision & F1 & Specificity & FPR
  & Abstention & Coverage & Risk \\
  \midrule
}

\newcommand{\TaskModelGroup}[1]{%
  \multicolumn{10}{@{}l}{%
    \textcolor{TaskGroupBlue}{\textbf{#1}}} \\
  \addlinespace[1pt]
}

\newcommand{\sensitivitypanel}[1]{%
  \IfFileExists{sec/fig/#1.pdf}%
    {\includegraphics[width=0.318\textwidth]{sec/fig/#1.pdf}}%
    {\includegraphics[width=0.318\textwidth]{sec/fig/#1_preview.png}}}

\definecolor{cvprblue}{rgb}{0.21,0.49,0.74}
\usepackage[pagebackref,breaklinks,colorlinks,allcolors=cvprblue]{hyperref}
\usepackage{multirow}
\usepackage{booktabs}
\usepackage[dvipsnames]{xcolor}
\usepackage{graphicx}
\usepackage{xcolor}
\usepackage{amssymb}

\usepackage{algorithm}
\usepackage{algpseudocode}
\usepackage{indentfirst}
\definecolor{MTDGain}{HTML}{D65F32}
\definecolor{MTDDrop}{HTML}{2878A5}

\definecolor{posdelta}{RGB}{210,75,45}
\definecolor{negdelta}{RGB}{45,105,180}

\newcommand{\posdelta}[1]{%
  \textsubscript{\textcolor{posdelta}{+#1}}%
}
\newcommand{\negdelta}[1]{%
  \textsubscript{\textcolor{negdelta}{-#1}}%
}

\newcommand{\MTDup}[2]{%
  \ensuremath{#1_{\textcolor{MTDGain}{\scriptscriptstyle +#2}}}%
}

\newcommand{\MTDbest}[2]{%
  \ensuremath{\mathbf{#1}_{\textcolor{MTDGain}{\scriptscriptstyle +#2}}}%
}

\def\confName{CVPR}
\def\confYear{2027}

\title{
Harness-AD: A Plug-and-Play Evidence Verification Framework for Frozen Anomaly Detectors under Continual Appearance Drift
}

\author{
Chengcheng Xing, \quad Zhenwen Ji, \quad Yibowen Zhao,\\
Yonghui Xu, \quad Lizhen Cui, \quad Yanyu Xu$^{*}$\\[0.5ex]
Joint SDU--NTU Centre for Artificial Intelligence Research (C-FAIR)\\
Shandong University, Jinan, China\\[0.5ex]
{\tt\small 202420908@mail.sdu.edu.cn \quad
singerawen@163.com \quad
ybw.zhao@mail.sdu.edu.cn}\\
{\tt\small xuyonghui@sdu.edu.cn \quad
clz@sdu.edu.cn \quad
xu\_yanyu@sdu.edu.cn}\\[0.5ex]
$^{*}$Corresponding author
}

\begin{document}
\maketitle


\begin{abstract}

Industrial anomaly detection on production lines faces continual appearance drift: illumination, imaging conditions, and material batches change, while genuine defects remain rare and often subtle. A frozen detector may mistake benign changes for defects or miss local faults, and additional observations do not necessarily resolve the ambiguity. We introduce Harness-AD, a plug-and-play framework that verifies and selectively corrects predictions from frozen industrial anomaly detectors. It calibrates heterogeneous detector outputs and screens their reliability under mild appearance perturbations. Claims requiring further examination are supported by local visual cues that undergo review before being admitted as evidence. For unresolved defect and benign explanations, Harness-AD prespecifies a repair intervention and a matched control, validates both edits, and compares their responses from the same detector. A bounded verification policy then accepts a supported
label, requests targeted evidence, or abstains. Across 30 tasks in the MTD continuous-drift benchmark, Harness-AD improves image-level accuracy by 12.13--27.46 percentage points and recall by 20.27--58.07 points over four corresponding frozen detectors, while maintaining 97.99--99.70\% decision coverage. The code will be made public once the work has been accepted.
\end{abstract}

\section{Introduction}
\label{sec:intro}

Industrial visual anomaly detection supports automated quality inspection by identifying defective products from images~\cite{DinoSa} \cite{Triad}\cite{Xing}. On a production line, a deployed detector may inspect the same product category over time as illumination, reflections, camera conditions, and material batches change~\cite{DinoSa,MVTec2}. Under this continual drift, benign changes can trigger false alarms while subtle defects may be missed~\cite{IADDS,AADS}, and labeled defects from new conditions are scarce~\cite{MVTec}. Reliable inspection therefore requires checking whether each detector response reflects a genuine defect or benign drift while retaining sensitivity to subtle faults.
\begin{figure}[t]
    \centering
    \includegraphics[width=0.93\linewidth]{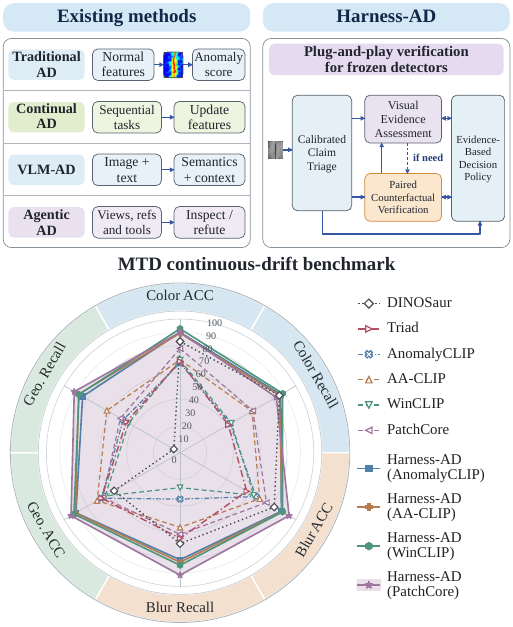}
    \caption{Top: Harness-AD compared with existing anomaly
detection methods. Bottom: MTD accuracy and recall averaged over ten tasks per color, blur, or geometric shift.
Same-colour traces denote base detectors (dashed) and
Harness-AD variants (solid).
}
    \label{fig:Leidatu}
\end{figure}

Existing methods address different aspects of this problem, as shown in Fig.~\ref{fig:Leidatu}. Feature-based methods, represented by PatchCore~\cite{PatchCore} and related methods, generate anomaly scores and localisation maps through normal feature modelling~\cite{PaDiM, Cflow-ad}, reconstruction errors~\cite{recon_1, recon_2, recon_3,UniAD}, or local neighbourhood relations~\cite{lnr_1, lnr_2, lnr_3}. Vision-language methods such as Anomaly-OV~\cite{Anomaly-OV} and Triad add semantic interpretation and manufacturing context to anomaly judgments~\cite{Triad}. Agentic methods further acquire local views, references, and tool outputs through iterative inspection or refutation~\cite{AnomalyAgent,miao2026agentiadagenticindustrialanomaly,jiang2026anomalyclawuniversalvisualanomaly}. Continual Anomaly Detection (CAD) methods update learned representations, prompts, or stored normality as inspection conditions evolve~\cite{OneforMore}; DINOSaur, for example, retains a frozen feature backbone while updating task-specific memories~\cite{DNE,UCAD,DinoSa}. These advances improve detection or broaden the information available for inspection, but a score, visual description, or additional tool response does not by itself establish whether a particular prediction from an existing detector is supported~\cite{MMAD}. This motivates a complementary question: when the deployed detector remains frozen as conditions change, how can its individual predictions be verified against defect and benign explanations, corrected when warranted, or withheld when the evidence is insufficient?

General-purpose agent harness frameworks support iterative inspection by connecting models to tools, preserving interaction histories, and controlling the agent loop~\cite{OpenHands}. DeepSeek Harness provides model adapters, tool registries, and session logs~\cite{DeepSeekHarness}. These facilities organize information acquisition and recording but cannot alone define sufficient defect evidence. Without task-specific checks, agents may accumulate conflicting observations~\cite{AgentTools} or interpret score changes after editing without verifying preservation of relevant visual structure~\cite{DVCE,DiG-IN}. Reliable verification under appearance drift thus requires explicit rules for reviewing visual claims~\cite{IMMHS}, testing competing explanations, admitting edited-image evidence, and stopping when remaining uncertainty cannot be resolved.

We propose \textbf{Harness-AD}, a plug-and-play evidence
verification framework for frozen industrial anomaly detectors.
Detector outputs become initial claims, with parameters and
normality memory fixed.
\textbf{Calibrated Claim Triage} calibrates heterogeneous scores~\cite{DNNCalibration},
accepts claims passing a source-fitted gate, and uses perturbation
diagnostics to guide inspection of deferred claims.
\textbf{Visual Evidence Assessment} acquires local cues as needed~\cite{MuSc},
separates visible observations from defect and benign explanations,
and reviews their visual basis before evidence admission.
The Adjustor proposes checks for unresolved questions.
\textbf{Paired Counterfactual Verification} prespecifies a repair,
matched control, and expected response direction.
Once both edits pass validation, the same detector evaluates
their differential response to inform the disputed claim
without directly changing its label.
The \textbf{Evidence-Based Decision Policy} accepts labels meeting
applicable evidence requirements, requests targeted checks,
or abstains with insufficient evidence~\cite{SelectiveClassification} and no eligible action
within execution limits.
This establishes a bounded, reviewable decision process.


Experiments on the MTD continuous-drift benchmark cover 30 tasks with color, blur, and geometric shifts. Compared with DINOSaur, Harness-AD with PatchCore improves mean image-level accuracy from 73.84\% to 92.86\% and recall from 53.04\% to 88.72\%, with consistent gains over all four corresponding base detectors. Decision coverage in the main comparison
remains between 97.99\% and 99.70\%, with abstentions counted
as accuracy errors. These results support that our controlled evidence verification enables effective anomaly detection under continual appearance drift under changing factory conditions.

The contributions could be summarized as:
\begin{itemize}
    \item We introduce Harness-AD, a plug-and-play framework for verifying individual predictions from frozen industrial anomaly detectors under continual appearance drift. It converts heterogeneous detector outputs into claims and makes decisions to accept, inspect further, or abstain.
    \item We develop a verification workflow that screens detector reliability and reviews local visual observations before using them as decision evidence. For unresolved explanations, it prespecifies an intervention and matched control, checks edit validity, and treats paired detector responses as evidence rather than automatic label changes.
    \item On 30 MTD drift tasks, Harness-AD improves accuracy by 12.13--27.46 percentage points and recall by 20.27--58.07 points across four frozen base detectors, while maintaining 97.99--99.70\% decision coverage.
\end{itemize}

\section{Related Work}
\label{sec:relatedwork}

\textbf{Advances in Industrial Anomaly Detection.} Industrial anomaly detection has evolved from normal appearance modeling to continual adaptation and semantic reasoning~\cite{UCAD, DinoSa, Triad, AnomalyAgent}. Conventional methods identify deviations from learned normality through normal feature distributions or reconstruction of normal images and features~\cite{PaDiM,PatchCore}. Under changing inspection conditions, continual methods~\cite{UCAD,DinoSa} retain prior knowledge while incorporating new observations. Representative approaches preserve normal embedding distributions~\cite{PaDiM, Cflow-ad}, constrain reconstruction updates~\cite{recon_1, recon_3, recon_2, UniAD}, or combine learned prompts with task-specific knowledge~\cite{WinCLIP, Xing}. DINOSaur~\cite{DinoSa} addresses progressive appearance drift through spatially indexed memories on a frozen backbone. Foundation models add transferable visual-linguistic knowledge: WinCLIP~\cite{WinCLIP} and AnomalyCLIP~\cite{AnomalyCLIP} use visual-text alignment, while LLMs and MLLMs enable semantic interpretation and contextual reasoning~\cite{Triad}. 
Complementing normality representation, adaptation, and reasoning, our work examines whether individual predictions from an existing frozen detector are sufficiently supported under drift.

\begin{figure*}[t]
    \centering
    \includegraphics[width=\linewidth]{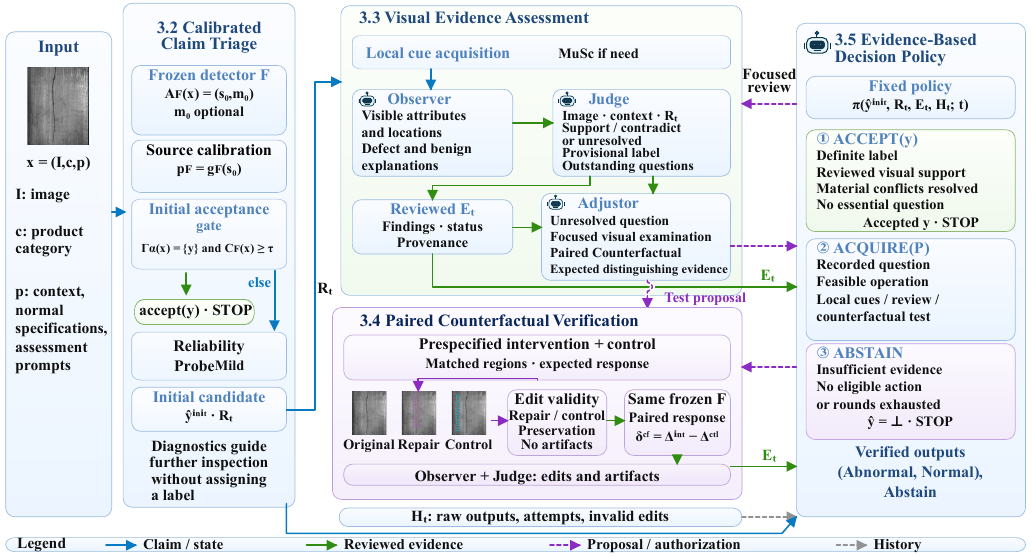}
    \caption{Overview of Harness-AD. Calibrated claim triage, visual evidence assessment, and paired counterfactual verification support a fixed policy that accepts a label, requests further inspection, or abstains.}
    \label{fig:verification_flow}
\end{figure*}

\textbf{Agent Harness.} Agent harnesses organize model execution through explicit interfaces for tools, memory, and workflow control. Earlier systems establish complementary foundations, with MemGPT~\cite{MemGPT} managing information across memory tiers. Recent work further investigates how these execution structures support extended tasks. Harness-1~\cite{Harness1} maintains search state outside the policy while training the agent to make retrieval and verification decisions. Meta-Harness~\cite{MetaHarness} searches over harness code using previous evaluations and execution traces, while MemoHarness~\cite{1117Memoharness} retrieves accumulated experience to adapt its control configuration to individual tasks. From a systems perspective, DeepSeek Harness~\cite{DeepSeekHarness} implements model adapters, tools, session logs, and the agent loop as replaceable plugins, supporting execution environments. These control mechanisms offer a basis for more rigorous industrial inspection when deployed detectors encounter continual distribution drift.

\section{Method}
\label{sec:method}

\subsection{Problem Formulation}
\label{sec:problem_formulation}
\label{sec:framework_overview}

We consider repeated inspection of a product category under evolving production conditions: changes in illumination, reflection, imaging, and material batches alter normal appearance, while defects may remain subtle and localized. Continual anomaly detection addresses such shifts by updating a detector or its representation of normality. We instead study whether predictions from an existing detector can be verified and, when warranted, corrected without such updates. To this end, we propose Harness-AD, a plug-and-play verification framework that keeps the detector and its normality memory frozen and abstains when the available evidence cannot justify a decision.

Let $F$ denote the frozen detector and $x=(I,c,p)$ a test sample, where $I$ is an image, $c$ its product category, and $p$ the available manufacturing context, normal specifications, and assessment prompts~\cite{Triad}. The ModelAdapter $A_F$ passes only supported inputs to $F$ and returns $o_0=A_F(x)=(s_0,m_0)$: an image-level anomaly score and an optional anomaly map ($m_0=\varnothing$ if unavailable). The calibrated abnormality probability $p_F(x)$ is used to
construct the initial detection set
$\Gamma_\alpha(x)\subseteq\mathcal Y$, where
$\mathcal Y=\{\mathrm{normal},\mathrm{abnormal}\}$.
We define the initial candidate as
\begin{equation}
\hat y^{\mathrm{init}}
=
\begin{cases}
y, & \Gamma_\alpha(x)=\{y\},\\
\bot, & |\Gamma_\alpha(x)|\neq 1.
\end{cases}
\label{eq:initial_candidate}
\end{equation}
Here, $\hat y^{\mathrm{init}}=\bot$ indicates that initial
screening has not identified a unique candidate; it does
not terminate inspection.
A singleton determines the candidate label, while automatic
acceptance additionally requires the confidence condition
in Sec.~\ref{sec:claim_formation_v1}.
The Judge returns a provisional label
$\tilde y_t\in\mathcal Y\cup\{\bot\}$.
The final output $\hat y\in\mathcal Y\cup\{\bot\}$ confirms
or corrects a definite initial candidate, resolves an
initially uncertain case, or abstains.
For the final output, $\bot$ denotes terminal abstention.

As in Fig.~\ref{fig:verification_flow}, source-fitted rules first triage detector claims (Sec.~\ref{sec:claim_formation_v1}); cases that do not pass the initial acceptance receive local visual assessment (Sec.~\ref{sec:claim_examination_v1}) and, when a competing explanation remains testable, paired counterfactual verification (Sec.~\ref{sec:counterfactual_v1}). A decision policy admits only reviewed evidence and stops at acceptance or abstention (Sec.~\ref{sec:verification_policy_v1}). Initial screening is indexed by $t=1$, followed by at most two inspection rounds, $t\in\{2,3\}$.

\subsection{Calibrated Claim Triage}
\label{sec:claim_formation_v1}

The first stage determines whether a detector claim can be accepted using source-calibrated evidence or requires further inspection. It separates the initial acceptance gate from perturbation diagnostics, which inform subsequent checks without independently assigning a label.

\textbf{Source calibration.} Detector scores are not directly comparable across architectures. We partition labeled source images into disjoint fitting and calibration splits, $\mathcal D_{\mathrm{fit}}$ and $\mathcal D_{\mathrm{cal}}$, before generating target shifts. A detector-specific sigmoid mapping $g_F$ fitted on $\mathcal D_{\mathrm{fit}}$ yields $p_F(x)=g_F(s_0(x))$. With $g_F$ fixed, $\mathcal D_{\mathrm{cal}}$ determines the nonconformity quantile $q_\alpha$; $\mathcal D_{\mathrm{fit}}$ determines the initial acceptance threshold $\tau$ under a source-domain accepted-error constraint. These rules remain fixed during target evaluation. We use the resulting set for triage, without claiming conformal coverage after appearance drift. The threshold search and split sizes are detailed in the Appendix.

\textbf{Initial acceptance gate.} For $y\in\mathcal Y$, define $r(x,\mathrm{normal})=p_F(x)$ and $r(x,\mathrm{abnormal})=1-p_F(x)$ according to~\cite{ComPre} . The detection set and calibrated confidence are
\begin{equation}
\begin{aligned}
\Gamma_\alpha(x)&=\{y\in\mathcal Y:r(x,y)\leq q_\alpha\},\\
C_F(x)&=\max\{p_F(x),1-p_F(x)\}.
\end{aligned}
\label{eq:claim_gate}
\end{equation}
The initial gate accepts $y$ and stops only if
$\Gamma_\alpha(x)=\{y\}$ and $C_F(x)\geq\tau$.
A singleton with insufficient confidence retains its
candidate label but proceeds to examination.
Empty and two label sets have no definite initial candidate
and also proceed to examination.

\textbf{Perturbation diagnostics.} For claims requiring further examination, the Reliability Probe applies fixed, mild transformations $T_0=\mathrm{Id},T_1,\ldots,T_K$ intended to preserve defect status and records their scores $s_k$. Its relative instability is $d_{\mathrm{rob}}(x)=\operatorname{Std}(s_{0:K})/\max(|\operatorname{Mean}(s_{0:K})|,\zeta)$, where $\zeta>0$. This diagnostic informs subsequent inspection but does not enter the initial acceptance gate: a stable response does not establish correctness. The calibrated claim, set, and available diagnostic values form the detector-evidence state $R_t$.

\begin{table*}[t]
\centering
\caption{
Main results on the MTD continuous-drift benchmark (\%), averaged over ten tasks.
Each Harness-AD variant uses the detector in parentheses
as its frozen base detector, and MLLM is Qwen3-VL-Plus.
Colored subscripts indicate gains over the corresponding
base detector in percentage points.
Bold indicates the best result among the four Harness-AD
variants for each metric and shift.
}
\label{tab:main_results}

\begingroup
\footnotesize
\setlength{\tabcolsep}{2.5pt}
\setlength{\arrayrulewidth}{0.3pt}
\renewcommand{\arraystretch}{1.16}
\setlength{\aboverulesep}{0.35ex}
\setlength{\belowrulesep}{0.35ex}

\begin{tabular*}{\textwidth}{
@{\extracolsep{\fill}}l cccccc@{}
}
\toprule[0.9pt]

\multicolumn{1}{@{}l}{}
& \multicolumn{2}{c}{\textbf{MTD--Color}}
& \multicolumn{2}{c}{\textbf{MTD--Blur}}
& \multicolumn{2}{c}{\textbf{MTD--Geometric}} \\

\cmidrule(lr){2-3}
\cmidrule(lr){4-5}
\cmidrule(lr){6-7}

\textbf{Method}
& ACC $\uparrow$
& Recall $\uparrow$
& ACC $\uparrow$
& Recall $\uparrow$
& ACC $\uparrow$
& Recall $\uparrow$ \\

\midrule[0.6pt]

\multicolumn{7}{c}{\textit{Continual anomaly detection}} \\
\midrule[0.3pt]

DNE~\cite{DNE}
& 53.12 & 31.27
& 57.08 & 6.53
& 51.94 & 33.86 \\

IUF~\cite{IUF}
& 52.87 & 29.76
& 56.91 & 4.47
& 58.62 & 5.14 \\

UCAD~\cite{UCAD}
& 58.83 & 14.62
& 58.37 & 13.28
& 55.06 & 10.36 \\

DINOSaur~\cite{DinoSa}
& 83.27 & 85.74
& 81.34 & 68.02
& 56.92 & 5.37 \\

\midrule[0.6pt]

\multicolumn{7}{c}{\textit{Visual anomaly detection}} \\
\midrule[0.3pt]

AnomalyCLIP~\cite{AnomalyCLIP}
& 67.26 & 43.30
& 65.62 & 34.71
& 68.01 & 49.14 \\

AA-CLIP~\cite{AA-CLIP}
& 69.57 & 62.20
& 68.82 & 55.84
& 71.65 & 63.23 \\

WinCLIP~\cite{WinCLIP}
& 69.35 & 44.33
& 63.62 & 26.12
& 64.66 & 44.33 \\

PatchCore~\cite{PatchCore}
& 78.05 & 62.89
& 74.63 & 61.00
& 66.74 & 51.55 \\

\midrule[0.6pt]

\multicolumn{7}{c}{\textit{LLM-based anomaly analysis}} \\
\midrule[0.3pt]

Triad~\cite{Triad}
& 68.38 & 41.75
& 57.59 & 64.09
& 67.93 & 46.22 \\

AnomalyGPT~\cite{AnomalyGPT}
& 59.30 & 66.32
& 57.14 & 76.80
& 49.18 & 84.71 \\

DeepSeek-Harness~\cite{DeepSeekHarness}
& 58.85 & 73.20
& 53.57 & 49.66
& 59.30 & 67.01 \\

Harness-1~\cite{Harness1}
& 34.15 & 30.41
& 38.39 & 24.23
& 35.71 & 28.35 \\

\midrule[0.6pt]

\multicolumn{7}{c}{\textit{Harness-AD (ours)}} \\
\midrule[0.3pt]

Harness-AD (AnomalyCLIP)
& \MTDup{90.18}{22.92}
& \MTDup{87.11}{43.81}
& \MTDup{87.50}{21.88}
& \MTDup{80.07}{45.36}
& \MTDup{89.96}{21.95}
& \MTDup{84.19}{35.05} \\

Harness-AD (AA-CLIP)
& \MTDup{89.51}{19.94}
& \MTDup{85.74}{23.54}
& \MTDup{88.17}{19.35}
& \MTDup{81.96}{26.12}
& \MTDup{90.40}{18.75}
& \MTDup{87.63}{24.40} \\

Harness-AD (WinCLIP)
& \MTDbest{92.78}{23.43}
& \MTDbest{88.66}{44.33}
& \MTDup{88.54}{24.92}
& \MTDup{84.19}{58.07}
& \MTDup{91.74}{27.08}
& \MTDup{87.29}{42.96} \\

Harness-AD (PatchCore)
& \MTDup{90.18}{12.13}
& \MTDup{83.16}{20.27}
& \MTDbest{94.20}{19.57}
& \MTDbest{91.58}{30.58}
& \MTDbest{94.20}{27.46}
& \MTDbest{91.41}{39.86} \\

\bottomrule[0.9pt]
\end{tabular*}

\endgroup
\end{table*}

\subsection{Visual Evidence Assessment}
\label{sec:claim_examination_v1}
Claims deferred by the initial gate require evidence that distinguishes a defect from benign visual variation. This stage acquires local cues when needed, assesses competing interpretations against visible image content, and admits findings for decision-making only after their visual basis has been examined.

\textbf{Local cue acquisition.} If the unresolved claim lacks adequate spatial cues, MuSc supplies a complementary anomaly map and candidate regions. We calibrate its score separately and record disagreement $d_{\mathrm{cross}}(x)=|p_F(x)-p_{\mathrm{MuSc}}(x)|$. Agreement does not justify acceptance, and disagreement does not identify which detector is correct. MuSc outputs can guide inspection, but their associated visual findings require review before supporting a decision. The permissible unlabeled image pool is specified in the appendix.

\textbf{Observation and evidence assessment.} The Observer examines the original image and available localization cues, describing visible attributes and locations separately from possible defect and benign explanations. The Judge checks each description against the same visual inputs, manufacturing context, and $R_t$, recording \texttt{support}, \texttt{contradict}, or \texttt{unresolved} with its visual basis. It also returns a provisional $\tilde y_t$ and outstanding questions. Reviewed findings, status, and provenance enter $E_t$; raw outputs and attempts remain in the execution record $H_t$. Neither an unreviewed description nor the Judge's reported confidence independently changes the label.

\textbf{Question-directed inspection.} When plausible explanations remain unresolved, the Adjustor states the question, proposed observation or test, and evidence expected to distinguish them. It may focus a subsequent visual examination, modify or propose the paired counterfactual verification in Sec.~\ref{sec:counterfactual_v1}. The policy authorizes only feasible proposals relevant to the evidence gap; the Adjustor cannot change the acceptance criteria. Crop construction and role instructions are provided in the appendix.

\subsection{Paired Counterfactual Verification}
\label{sec:counterfactual_v1}
When reviewed visual findings leave a localized explanation in dispute, Harness-AD tests whether the frozen detector responds specifically to that structure. The intervention and matched control are fixed before editing; only valid edits and their reviewed differential response can inform the decision.

\textbf{Prespecified intervention--control test.} For a disputed structure, the Adjustor fixes an intervention region $M_t^{\mathrm{int}}$, a nearby, nonoverlapping control region $M_t^{\mathrm{ctl}}$ with comparable area and appearance, their edit instructions, and the expected response direction \emph{before} generating or scoring either image. The intervention repairs the disputed structure; the matched control receives a comparable edit while preserving it. The same repair test can examine a suspected missed defect without inserting a new one. If no credible control exists, the comparison is not used to revise a label.

\textbf{Edit validity before rescoring.} A shared editor produces $I_t^{\mathrm{int}}$ and $I_t^{\mathrm{ctl}}$, preserving pixels outside their respective masks. Programmatic checks and visual examination assess whether the repair was completed, the control retained the structure, surrounding content was preserved, and artifacts were avoided. A quality status $q_t^{\mathrm{edit}}\in\{\mathrm{pass},\mathrm{fail},\mathrm{uncertain}\}$ is assigned before detector reevaluation. Only a pair marked \texttt{pass} can contribute counterfactual evidence; failed or uncertain 
edits are handled under the execution limit.

\textbf{Paired response as reviewed evidence.} The same $F$, adapter, preprocessing, and reference conditions evaluate the original and both edited images. For detector maps $m_t^v$, let $r_{t,a}^v$ be their mean response over the prespecified mask $M_t^a$. The differential effect is
\begin{equation}
\begin{aligned}
r_{t,a}^v&=\frac{\sum_u M_t^a(u)m_t^v(u)}{\sum_u M_t^a(u)},\\
\Delta_t^a&=r_{t,a}^{\mathrm{orig}}-r_{t,a}^{a},\quad a\in\{\mathrm{int},\mathrm{ctl}\},\\
\delta_t^{\mathrm{CF}}&=\Delta_t^{\mathrm{int}}-\Delta_t^{\mathrm{ctl}}.
\end{aligned}
\label{eq:paired_effect}
\end{equation}
For detectors without native anomaly maps, we compute
the paired response from the image-level scores of the
same frozen detector:
\begin{equation}
\delta_{t,\mathrm{global}}^{\mathrm{CF}}
=
(s_t^{\mathrm{orig}}-s_t^{\mathrm{int}})
-
(s_t^{\mathrm{orig}}-s_t^{\mathrm{ctl}}).
\end{equation}
The response definition is determined by detector capability
before evaluating the edited images, regional map responses
are used when native anomaly maps are available, and
image-level scores are used otherwise.
The same response definition is retained throughout
each paired comparison and its perturbation checks.
A positive, perturbation-stable paired response is
consistent with the prespecified repair hypothesis,
but does not establish that the structure is a true defect.
The Observer and Judge inspect the actual edits and
alternative artifact explanations before the result
enters $E_t$.
Neither a single score change nor the paired response
directly changes the label.

\begin{table*}[t]
\centering
\caption{
Additional detection and abstention results on the MTD
continuous-drift benchmark (\%), averaged over ten tasks.
Each configuration uses the parenthesized detector as its
frozen base. MLLM using Qwen3-VL-PLUS. Reject is the rejection rate; selective risk
is the error rate on accepted samples. Colored subscripts
denote changes relative to DINOSaur in percentage points
(orange: increase; blue: decrease). Bold marks the highest
Precision, F1, Specificity, and Coverage, and the lowest
FPR and Selective Risk for each shift.
}
\label{tab:selective_results}
\setlength{\tabcolsep}{3.5pt}
\renewcommand{\arraystretch}{1.12}
\scriptsize
\begin{tabular}{l|ccccccccc}
\toprule
Method
& ACC $\uparrow$
& Recall $\uparrow$
& Precision $\uparrow$
& F1 $\uparrow$
& Specificity $\uparrow$
& FPR $\downarrow$
& Reject
& Coverage $\uparrow$
& \shortstack{Selective Risk $\downarrow$} \\
\midrule

\multicolumn{10}{c}{\textit{Appearance Shift: MTD--Color}} \\
\cmidrule(lr){1-10}
\textsc{DINOSaur}
& 83.27 & 85.74 & -- & -- & -- & -- & -- & -- & -- \\
Harness-AD (AA-CLIP)
& 89.51\posdelta{6.24}
& 85.74\posdelta{0.00}
& 90.59 & 88.09 & 92.39 & 6.82 & 0.89 & 99.11 & 9.68 \\
Harness-AD (AnomalyCLIP)
& 90.18\posdelta{6.91}
& 87.11\posdelta{1.37}
& 90.52 & 88.76 & 92.52 & 6.96 & 0.52
& \textbf{99.48} & 9.35 \\
Harness-AD (PatchCore)
& 90.18\posdelta{6.91}
& 83.16\negdelta{2.58}
& \textbf{95.32} & 88.68 & 95.54
& \textbf{3.15} & 1.64 & 98.36 & 8.34 \\
Harness-AD (WinCLIP)
& 92.78\posdelta{9.51}
& 88.66\posdelta{2.92}
& 95.06 & \textbf{91.72} & \textbf{95.93}
& 3.54 & 0.89 & 99.11 & \textbf{6.38} \\
\midrule

\multicolumn{10}{c}{\textit{Appearance Shift: MTD--Blur}} \\
\cmidrule(lr){1-10}
\textsc{DINOSaur}
& 81.34 & 68.02 & -- & -- & -- & -- & -- & -- & -- \\
Harness-AD (AnomalyCLIP)
& 87.50\posdelta{6.16}
& 80.07\posdelta{12.05}
& 91.58 & 85.18 & 93.18 & 5.64 & 1.19 & 98.81 & 11.47 \\
Harness-AD (AA-CLIP)
& 88.17\posdelta{6.83}
& 81.96\posdelta{13.94}
& 91.53 & 86.37 & 92.91 & 5.77 & 1.93 & 98.07 & 10.11 \\
Harness-AD (WinCLIP)
& 88.54\posdelta{7.20}
& 84.19\posdelta{16.17}
& 90.67 & 87.14 & 91.86 & 6.56 & 2.01 & 97.99 & 9.71 \\
Harness-AD (PatchCore)
& 94.20\posdelta{12.86}
& 91.58\posdelta{23.56}
& \textbf{95.19} & \textbf{93.35}
& \textbf{96.19} & \textbf{3.54}
& 0.60 & \textbf{99.40} & \textbf{5.24} \\
\midrule

\multicolumn{10}{c}{\textit{Appearance Shift: MTD--Geometric}} \\
\cmidrule(lr){1-10}
\textsc{DINOSaur}
& 56.92 & 5.37 & -- & -- & -- & -- & -- & -- & -- \\
Harness-AD (AnomalyCLIP)
& 89.96\posdelta{33.04}
& 84.19\posdelta{78.82}
& 92.89 & 88.24 & 94.36 & 4.99 & 1.04 & 98.96 & 9.10 \\
Harness-AD (AA-CLIP)
& 90.40\posdelta{33.48}
& 87.63\posdelta{82.26}
& 91.43 & 89.46 & 92.52 & 6.30 & 0.97 & 99.03 & 8.71 \\
Harness-AD (WinCLIP)
& 91.74\posdelta{34.82}
& 87.29\posdelta{81.92}
& 94.96 & 90.85 & 95.14 & 3.54 & 1.12 & 98.88 & 7.24 \\
Harness-AD (PatchCore)
& 94.20\posdelta{37.28}
& 91.41\posdelta{86.04}
& \textbf{95.38} & \textbf{93.33}
& \textbf{96.33} & \textbf{3.41}
& 0.30 & \textbf{99.70} & \textbf{5.52} \\
\bottomrule
\end{tabular}
\end{table*}

\subsection{Evidence-Based Decision Policy}
\label{sec:verification_policy_v1}
The preceding stages produce calibrated detector signals, reviewed visual findings, and, when eligible, validated paired responses. The fixed policy determines whether this evidence supports a label, warrants another targeted check, or requires abstention.
The fixed policy maps the detector state, reviewed evidence, execution history, and current round to one of three actions:
\begin{equation}
\begin{aligned}
\pi(\hat y^{\mathrm{init}},R_t,E_t,H_t;t)\in
\{\operatorname{accept}(y),\\
\operatorname{acquire}(\mathcal P),\operatorname{abstain}\},\qquad y\in\mathcal Y.
\end{aligned}
\label{eq:verification_action}
\end{equation}

\textbf{Evidence requirements for acceptance and correction.} At $t=1$, only the label passing the gate in Sec.~\ref{sec:claim_formation_v1} may be accepted. After visual examination, $\operatorname{accept}(y)$ requires a definite label, supported findings relevant to $y$, an explicit resolution of material conflicts, and no unresolved request needed to establish that conclusion.

\textbf{Question-directed verification actions.} If evidence is insufficient, $\operatorname{acquire}(\mathcal P)$ selects a feasible operation addressing a recorded question: missing local cues, a focused re-examination, or a testable counterfactual challenge. Each sample has initial screening indexed by $t=1$, followed by at most two visual inspection cycles, $t\in\{2,3\}$,
with at most one paired challenge per cycle. The next action may refine the inspection focus but never the fixed acceptance rules.

\textbf{Abstention when evidence remains insufficient.}
The policy accepts $y$ and terminates inspection if the acceptance
conditions are met. Otherwise, it acquires evidence through an
eligible action if the round limit is not reached, and outputs
$\hat y=\bot$ otherwise. Invalid edits remain in $H_t$ and never
become decision evidence. Full action ordering and retry
are specified in the Appendix.

\newcommand{\up}[1]{\textcolor{ForestGreen}{\scriptsize$\uparrow$#1}}
\newcommand{\down}[1]{\textcolor{BrickRed}{\scriptsize$\downarrow$#1}}

\begin{table*}[t]
\centering
\caption{
Effect of MLLM substitution with WinCLIP fixed as the frozen anomaly detector.
All values are percentages and averaged over ten tasks.
Bold indicates the best value within each shift.
}
\label{tab:mllm_swap}
\setlength{\tabcolsep}{3.5pt}
\renewcommand{\arraystretch}{1.12}
\scriptsize
\begin{tabular}{l|ccccccccc}
\toprule
MLLM
& ACC $\uparrow$
& Recall $\uparrow$
& Precision $\uparrow$
& F1 $\uparrow$
& Specificity $\uparrow$
& FPR $\downarrow$
& Reject
& Coverage $\uparrow$
& \shortstack{Selective Risk $\downarrow$} \\
\midrule

\multicolumn{10}{c}{\textit{Appearance Shift: MTD--Color; Frozen Detector: WinCLIP}} \\
\cmidrule(lr){1-10}
Qwen3-VL-Plus
& 92.78 & 88.66 & 95.06 & 91.72 & 95.93 & \textbf{3.54} & 0.89 & 99.11 & 6.38 \\
Qwen3-VL-8B-Instruct
& 92.56 & 88.66 & 95.06 & 91.72 & 95.54 & \textbf{3.54} & 1.71 & 98.29 & \textbf{5.82} \\
GPT-6.1-sol
& \textbf{92.93} & \textbf{88.83} & 94.90 & 91.73 & \textbf{96.06} & 3.67 & 0.30 & \textbf{99.70} & 6.79 \\
GPT-5.6-sol
& \textbf{92.93} & \textbf{88.83} & \textbf{95.07} & \textbf{91.81}
& \textbf{96.06} & \textbf{3.54} & 0.45 & 99.55 & 6.65 \\
\midrule

\multicolumn{10}{c}{\textit{Appearance Shift: MTD--Blur; Frozen Detector: WinCLIP}} \\
\cmidrule(lr){1-10}
Qwen3-VL-Plus
& 88.54 & 84.19 & 90.67 & 87.14 & 91.86 & \textbf{6.56} & 2.01 & 97.99 & 9.71 \\
Qwen3-VL-8B-Instruct
& 87.57 & 84.36 & 90.13 & 87.01 & 90.03 & 6.96 & 3.87 & 96.13 & \textbf{9.01} \\
GPT-6.1-sol
& 89.06 & 84.54 & 90.69 & 87.33 & 92.52 & \textbf{6.56} & 0.82 & \textbf{99.18} & 10.23 \\
GPT-5.6-sol
& \textbf{89.29} & \textbf{84.71} & \textbf{90.71} & \textbf{87.43}
& \textbf{92.78} & \textbf{6.56} & 0.82 & \textbf{99.18} & 10.01 \\
\midrule

\multicolumn{10}{c}{\textit{Appearance Shift: MTD--Geometric; Frozen Detector: WinCLIP}} \\
\cmidrule(lr){1-10}
Qwen3-VL-Plus
& 91.74 & 87.29 & 94.96 & 90.85 & 95.14 & 3.54 & 1.12 & 98.88 & 7.24 \\
Qwen3-VL-8B-Instruct
& 91.00 & \textbf{87.46} & 94.97 & 90.96 & 93.70 & 3.54 & 2.98 & 97.02 & \textbf{6.23} \\
GPT-5.6-sol
& \textbf{92.41} & \textbf{87.46} & 94.96 & 90.96 & \textbf{96.19} & 3.54 & 0.22 & \textbf{99.78} & 7.39 \\
GPT-6.1-sol
& \textbf{92.41} & \textbf{87.46} & \textbf{95.15} & \textbf{91.04}
& \textbf{96.19} & \textbf{3.41} & 0.52 & 99.48 & 7.11 \\
\bottomrule
\end{tabular}
\end{table*}

\section{Experiment}
\label{sec:exp}

\subsection{Experimental Setup}
\label{sec:setup}

\textbf{Implementation Details.}
Local inference uses a six-GPU NVIDIA GeForce RTX 4090
server. Using the Qwen3-VL-Plus API for the MLLM models in Tables ~\ref{tab:main_results}, ~\ref{tab:selective_results}, and ~\ref{tab:mllm_swap}, and deploy Qwen3-VL-8B-Instruct locally for the other ablation experiments. More details in the Appendix.

\textbf{Benchmark.}
We follow the MTD continuous-drift construction introduced
by DINOSaur~\cite{DinoSa}.
It comprises Color, Geometric, and Blur shifts,
each with ten tasks of increasing distortion intensity.
The 30 tasks originate from 901 MTD test images.
All methods use identical pre-generated evaluation images
without additional random drift transformations,
while retaining their input resizing and normalization.

\textbf{Protocol.}
Before generating transformed samples, we randomly divide
the 901 originals into 200 source calibration images
and 701 evaluation images.
All variants of an original remain in the same partition.
Evaluation images and their variants are excluded from
calibration and policy selection,
and evaluation labels are used only for metrics.
The comparison uses the same evaluation images and drift tasks,
while retaining method-specific training and inference procedures.
Per-task results are averaged over ten tasks for each shift.

\textbf{Evaluation metrics.}
We report image-level accuracy (ACC), recall, precision,
F1, specificity, false positive rate (FPR),
coverage, and selective risk.
Coverage is the automatic-decision fraction,
selective risk its error rate,
and abstention rate one minus coverage.
Abstentions count as ACC errors, with anomalous abstentions
also counting as recall misses.
Specificity and FPR use all normal samples,
including abstentions, as their denominator.

\subsection{Main Results}
\label{sec:mainres}

\textbf{Detection performance.}
Table~\ref{tab:main_results} compares Harness-AD with
continual anomaly detection methods DNE~\cite{DNE}, IUF~\cite{IUF}, UCAD~\cite{UCAD},
and DINOSaur~\cite{DinoSa}, frozen detectors AnomalyCLIP~\cite{AnomalyCLIP}, AA-CLIP~\cite{AA-CLIP}, WinCLIP~\cite{WinCLIP}, and
PatchCore~\cite{PatchCore},
and LLM-based analysis Triad~\cite{Triad} and AnomalyGPT~\cite{AnomalyGPT} and harness baselines DeepSeek Harness~\cite{DeepSeekHarness} and
Harness-1~\cite{Harness1}. 

Compared with continual methods evaluated with permitted
updates, all four Harness-AD variants achieve higher
accuracy under each shift.
With PatchCore~\cite{PatchCore}, mean accuracy across the three shifts
increases from DINOSaur's 73.84\% to 92.86\%, and recall
from 53.04\% to 88.72\%.
These results support effective detection under the
evaluated continual appearance shifts while keeping
the base detector and its normality memory fixed. 

Compared with the corresponding frozen detectors,
Harness-AD improves accuracy by 12.13 to 27.46 percentage
points and recall by 20.27 to 58.07 points across all
four bases and three shifts.
For example, under Blur, WinCLIP accuracy increases
from 63.62\% to 88.54\%, and recall from 26.12\% to 84.19\%.
The consistent gains support its plug-and-play
applicability across the tested detectors and its
ability to reduce missed defects under appearance drift.

Finally, all four variants outperform Triad, AnomalyGPT,
DeepSeek Harness, and Harness-1 in accuracy under each shift.
Harness-1 is evaluated as an adapted text-based baseline,
using its released checkpoint with Qwen3-VL-8B-Instruct image
descriptions and task-specific instructions (Appendix).
Under Geometric drift, Harness-AD (PatchCore) achieves
94.20\% accuracy and 91.41\% recall, versus 49.18\% and
84.71\% for AnomalyGPT, supporting improved classification
and defect recall in this comparison.

\textbf{Coverage and decision reliability.}
Table~\ref{tab:selective_results} reports additional detection and abstention results.
Across all detector and drift combinations, coverage ranges
from 97.99\% to 99.70\%.
Under Blur and Geometric drift, the PatchCore variant achieves F1 scores of 93.35\% and 93.33\%, with FPRs of 3.54\% and 3.41\% and selective risks of 5.24\% and 5.52\%,
respectively.
These results characterize detection performance alongside
the coverage and error rate of automatic decisions.

\begin{table*}[t]
\centering
\caption{
Progressive component ablation with frozen WinCLIP and MLLM with Qwen3-VL-8B-Instruct.
Metrics are averaged over 30 drift tasks (\%).
Cov., Abst., and Risk denote coverage, abstention rate,
and selective risk.
}
\label{tab:ablation_components}

\begingroup
\footnotesize
\setlength{\tabcolsep}{2.5pt}
\renewcommand{\arraystretch}{1.15}

\begin{tabular*}{\textwidth}{
@{\extracolsep{\fill}}ccccccccccccc@{}
}
\toprule
\multicolumn{2}{c}{Claim screening}
& \multicolumn{2}{c}{Evidence examination}
& \multicolumn{2}{c}{Counterfactual}
& \multicolumn{7}{c}{Performance} \\
\cmidrule(lr){1-2}
\cmidrule(lr){3-4}
\cmidrule(lr){5-6}
\cmidrule(lr){7-13}

Calib.
& Screen
& Review
& \shortstack{Second\\review}
& Edit
& Gate
& ACC$\uparrow$
& Recall$\uparrow$
& Prec.$\uparrow$
& F1$\uparrow$
& Cov.
& Abst.
& Risk$\downarrow$ \\
\midrule

-- & -- & -- & None & None & --
& 65.88 & 38.26 & 69.90 & 48.67 & 100 & 0 & 34.12 \\

$\checkmark$ & -- & -- & None & None & --
& 72.17 &  52.12  & 76.22 & 61.56 & 100 & 0 & 27.83 \\

$\checkmark$ & $\checkmark$ & -- & None & None & --
& 70.68 & 50.40 & 84.52 & 62.60 & 91.94 & 8.06 & 23.14 \\

\midrule

$\checkmark$ & $\checkmark$ & $\checkmark$
& None & None & --
& 79.86 & 67.58 & 89.60 & 76.98 & 93.68 & 6.32 & 14.76 \\

$\checkmark$ & $\checkmark$ & $\checkmark$
& Fixed & None & --
& 83.33 & 74.46 & 90.84 & 81.81 & 94.86 & 5.14 & 12.17 \\

$\checkmark$ & $\checkmark$ & $\checkmark$
& Adjust & None & --
& 86.11 & 79.61 & 91.62 & 85.18 & 95.83 & 4.17 & 10.15 \\

\midrule

$\checkmark$ & $\checkmark$ & $\checkmark$
& Adjust & Repair & $\checkmark$
& 88.04 & 83.05 & 92.46 & 87.50 & 96.45 & 3.55 & 8.73 \\

$\checkmark$ & $\checkmark$ & $\checkmark$
& Adjust & Paired & $\checkmark$
& 90.38 & 86.83 &  93.39  & 89.90 & 97.15 & 2.85 & 7.02 \\

\bottomrule
\end{tabular*}
\endgroup
\end{table*}


\begin{table*}[t]
\centering
\caption{
Counterfactual verification on color from identical pre-action states
using Qwen3-VL-8B-Instruct. Metrics use a common cohort (\%):
Corr.\ and Harm are the fractions of initially incorrect and correct
candidates accepted as correct and incorrect, respectively.
}
\label{tab:cf_metrics}

\begingroup
\footnotesize
\setlength{\tabcolsep}{3pt}
\renewcommand{\arraystretch}{1.15}

\begin{tabular*}{\textwidth}{
@{\extracolsep{\fill}}lccccccc@{}
}
\toprule
Operation
& Quality gate
& ACC$\uparrow$
& Cov.
& Abst.
& Risk$\downarrow$
& Corr.$\uparrow$
& Harm$\downarrow$ \\
\midrule

No additional action
& N/A & 88.69 & 96.28 & 3.72 & 7.88 & 0.00 & 0.00 \\

Extra observation
& N/A & 89.81 & 97.10 & 2.90 & 7.51 & 5.51 & 0.33 \\

\midrule

Repair only
& $\checkmark$ & 90.40 & 97.02 & 2.98 & 6.83 & 11.81 & 0.66 \\

Paired edits
& $\checkmark$ & 92.56 & 98.29 & 1.71 & 5.83 & 29.13 & 0.25 \\

Paired edits
& Disabled & 92.11 & 99.63 & 0.37 & 7.54 & 31.50 & 1.40 \\

\bottomrule
\end{tabular*}
\endgroup
\end{table*}

\subsection{Ablation Studies}
\label{sec:ablation}

\textbf{Effect of the multimodal model.}
Table~\ref{tab:mllm_swap} compares MLLMs with WinCLIP fixed.
Accuracy gaps between the best and worst models are 0.37, 1.72,
and 1.41 percentage points under Color, Blur, and Geometric drift,
respectively. Model choice also affects coverage and selective risk.
Qwen3-VL-8B-Instruct has the lowest risk and coverage across all
shifts, while the GPT variants achieve higher accuracy and coverage
without consistently reducing risk. These results support
compatibility with the tested models and highlight the need to
consider these metrics jointly.

\textbf{Effect of calibrated claim triage.}
The source fitted score to probability mapping improves
accuracy and recall by 6.29 and 13.86 percentage points
at full coverage (Table~\ref{tab:ablation_components}).
Adding claim screening reduces coverage and both metrics,
but lowers selective risk from 27.83\% to 23.14\%.
Screening therefore trades immediate decision coverage
for more reliable acceptance and leaves unresolved claims
for further examination. These results evaluate the
screening components jointly.

\begin{table}[t]
\centering
\caption{
Verification policies under the same inspection cycle limit.
Detection metrics are macro averages over color task (\%).
}
\label{tab:ablation_policy}

\begingroup
\footnotesize
\setlength{\tabcolsep}{3pt}
\renewcommand{\arraystretch}{1.12}

\begin{tabular*}{\columnwidth}{
@{\extracolsep{\fill}}lcccc@{}
}
\toprule

\multicolumn{5}{@{}l}{
\textit{(a) Detection and selective performance}
} \\
\addlinespace[2pt]

Policy
& ACC$\uparrow$
& Recall$\uparrow$
& Cov.$\uparrow$
& Risk$\downarrow$ \\
\midrule

Harness-1
& 34.35 & 24.83 & 53.48 & 35.76 \\

DeepSeekHarness
& 57.24 & 63.29 & 94.64 & 39.52 \\

Forced decision
& 93.01 & 89.00 & 100.00 & 6.99 \\

Harness-AD (full)
& 92.56 & 88.66 & 98.29 & 5.82 \\

\midrule

\multicolumn{5}{@{}l}{
\textit{(b) Resource use per image}
} \\
\addlinespace[2pt]

Policy
& D calls
& V calls
& G calls
& Time (s)$\downarrow$ \\
\midrule

Harness-1
& 0.00 &  2.00 &  0.00   &  40.76   \\

DeepSeekHarness
& 0.00 &  2.00 &  0.00   &  16.63   \\

Forced decision
& 6.00 &  1.97 &  0.32   &  11.44   \\

Harness-AD (full)
& 6.00 &  1.97 &  0.32   &  11.44   \\

\bottomrule
\end{tabular*}

\par\vspace{3pt}
\begin{minipage}{\columnwidth}
\footnotesize
\raggedright
D/V/G denote detector, multimodal model, and editor calls.
Time includes failed attempts and review.
Forced decision replaces abstention with the current candidate label. And  MLLM is Qwen3-VL-8B-Instruct.
\end{minipage}

\endgroup
\end{table}

\textbf{Effect of visual evidence assessment.}
Observer-Judge examination with optional MuSc cues improves accuracy
over screening alone by 9.18 percentage points
(Table~\ref{tab:ablation_components}).
This supports reviewed visual evidence for resolving
undecided cases, although evidence acquisition and review
are evaluated jointly. We compare one examination (\textit{None}) with two
examinations using fixed (\textit{Fixed}) or Adjustor-guided
(\textit{Adjust}) instructions. Both two-examination variants
retain the Judge. Fixed instructions improve accuracy
by 3.47 points over one examination, and Adjustor-guided
instructions add 2.78 points. The former comparison
measures the benefit of another examination. The latter
supports targeting unresolved evidence gaps through
refined instructions.

\textbf{Effect of paired counterfactual verification.}
Paired verification improves accuracy over repair-only
verification by 2.34 percentage points
(Table~\ref{tab:ablation_components}).
Both editing variants retain the edit-quality gate.
On a common Color cohort with identical pre-action states,
it also outperforms extra observation
(Table~\ref{tab:cf_metrics}), supporting paired edits
as a source of useful decision evidence.
Reusing the same generated pairs, the edit-quality gate
reduces harmful reversals from 1.40\% to 0.25\%
at a coverage cost. This isolates the contribution
of edit validation from differences in generated content.

\textbf{Verification policy and computational cost.}
On Color tasks, replacing terminal abstention with the
current candidate label raises accuracy from 92.56\%
to 93.01\% but also selective risk from 5.82\% to 6.99\%
(Table~\ref{tab:ablation_policy}).
Both policies use identical tool calls and average
11.44\,s per image, including failed attempts and review.
Abstention therefore improves reliability among accepted
decisions at a coverage cost, without additional verification. The average inference time of Harness-AD is also lower than that of Harness-1 and DeepSeekHarness under the same inspection cycle limit.

\section{Conclusion}
\label{sec:conclusion}

We introduced Harness-AD, a plug-and-play framework verifying
and selectively correcting frozen industrial anomaly detector
predictions under continual appearance drift.
Its bounded policy combines source calibration, reviewed visual
findings, and validated paired counterfactual responses.
Experiments on 30 MTD tasks support controlled evidence verification under
evaluated appearance shifts without updating detector parameters
or normality memory. Future work may explore more efficient verification strategies
to better accommodate  industrial
inspection while preserving decision reliability.




{
    \small
    \bibliographystyle{ieeenat_fullname}
    \bibliography{main}
}

\input{sec/suppl}
\end{document}

%% file: sec/suppl.tex
\clearpage
\appendix

\noindent\textbf{Appendix Overview.}
This supplement has five sections.
Section~\ref{app:verification_protocol} details the four stages of
Harness-AD, from calibrated claim triage to the final decision.
Section~\ref{sec:supp_implementation} describes the experimental
setup, baselines, evaluation metrics, and inference cost measurements.
Section~\ref{sec:supp_task_results} compares WinCLIP and PatchCore
with and without Harness-AD on the ten tasks for each of the Color,
Blur, and Geometric shifts.
Section~\ref{sec:supp_random_seeds} evaluates Harness-AD (WinCLIP)
across five random splits of the source images into fitting and
calibration sets, using the same evaluation images throughout.
Section~\ref{sec:supp_case_studies} presents the prompts and recorded outputs for three Color-shift cases illustrating direct acceptance at screening, acceptance after focused visual inspection, and abstention when local evidence is insufficient to support a detection output override.

\section{Verification Protocol Details}
\label{app:verification_protocol}


\subsection{Calibrated Claim Triage}
\label{sec:supp_claim_triage}
\label{sec:supp_set_composition}
\label{sec:supp_gate_tolerance}
\label{sec:supp_sensitivity}

\textbf{Source split and detection set.}

We obtained the 901 MTD images from the dataset distributed
through the DINOSaur~\cite{DinoSa} code repository. Before generating the drift tasks, we randomly split these images into 200 labeled source
images and 701 evaluation images.
Each original image and its transformed variants remain in the same
partition. We further divide the 200 source images into two disjoint
subsets of 100 images each. We fit the detector-specific score mapping
$p_F(x)=g_F(s_0(x))$ on the fitting set $\mathcal D_{\mathrm{fit}}$.
With $g_F$ fixed, we use the held-out calibration set
$\mathcal D_{\mathrm{cal}}$ to determine the nonconformity quantile
$q_\alpha$.
For $\mathcal Y=\{\mathrm{normal},\mathrm{abnormal}\}$, the nonconformity scores are $r(x,\mathrm{normal})=p_F(x)$ and $r(x,\mathrm{abnormal})=1-p_F(x)$~\cite{ComPre}. With $g_F$ fixed, the cutoff is the higher empirical quantile of the true-label scores,
\begin{equation}
q_\alpha=\operatorname{Quantile}^{\mathrm{higher}}_{1-\alpha}
\bigl(\{r(x_i,y_i)\}_{(x_i,y_i)\in\mathcal D_{\mathrm{cal}}}\bigr).
\label{eq:supp_quantile}
\end{equation}
The detection set $\Gamma_\alpha(x)$ retains each detection output whose score is at most $q_\alpha$.

\textbf{Fitting the initial acceptance gate.}
With $g_F$ and $q_\alpha$ fixed, we select the threshold $\tau$ on $\mathcal D_{\mathrm{fit}}$. For each candidate threshold $\lambda$, let $\mathcal I_\lambda$ contain the fitting samples with a singleton detection set and confidence $C_F(x)=\max\{p_F(x),1-p_F(x)\}\geq\lambda$. Let $y_i^\Gamma$ denote the singleton detection output. The two rates used in the search are
\begin{equation}
\begin{aligned}
\mathrm{Acceptance}(\lambda)
 &= |\mathcal I_\lambda|/|\mathcal D_{\mathrm{fit}}|,\\
\widehat{\mathrm{Error}}_{\mathrm{acc}}(\lambda)
 &= \frac{1}{|\mathcal I_\lambda|}
    \sum_{i\in\mathcal I_\lambda}\mathbf{1}\{y_i^\Gamma\ne y_i\}.
\end{aligned}
\label{eq:supp_acceptance_rates}
\end{equation}
We maximize acceptance over thresholds with a nonempty accepted set and $\widehat{\mathrm{Error}}_{\mathrm{acc}}(\lambda)<\epsilon$. The default nominal miscoverage $\alpha=0.10$ and accepted-error tolerance $\epsilon=0.05$ are prescribed before evaluation. The mapping $g_F$, quantile $q_\alpha$, and acceptance threshold $\tau$ remain fixed during target evaluation. The nominal miscoverage level is a source calibration setting. The procedure makes no conformal coverage claim under target drift.


\begin{figure*}[t]
\centering
\begin{tabular*}{\textwidth}{@{}c@{\extracolsep{\fill}}cc@{}}
\sensitivitypanel{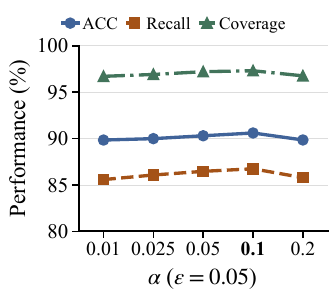} &
\sensitivitypanel{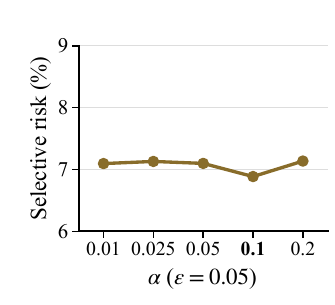} &
\sensitivitypanel{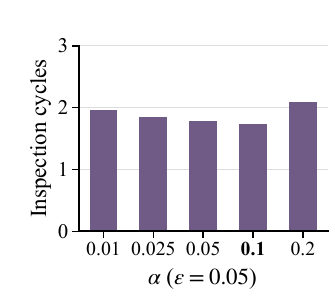} \\
\small (a) Final performance & \small (b) Final selective risk & \small (c) Mean inspection cycles \\[4pt]
\sensitivitypanel{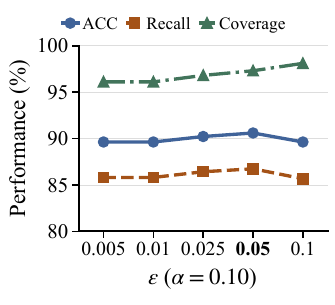} &
\sensitivitypanel{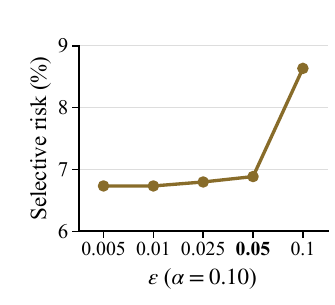} &
\sensitivitypanel{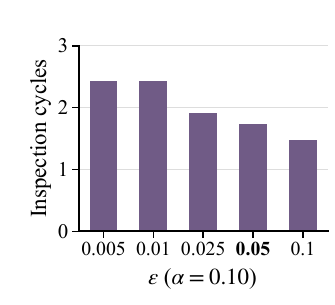} \\
\small (d) Final performance & \small (e) Final selective risk & \small (f) Mean inspection cycles
\end{tabular*}
\caption{Sensitivity to $\alpha$ (top, $\epsilon=0.05$) and
$\epsilon$ (bottom, $\alpha=0.1$) with frozen WinCLIP and
Qwen3-VL-8B-Instruct. Panels (a,d) show ACC, recall, and coverage, (b,e) show final
selective risk, and (c,f) show the mean number of inspection cycles, including initial screening.}
\label{fig:supp_sensitivity}
\end{figure*}
\textbf{Routing and perturbation diagnostics.}
At initial screening ($t=1$), a singleton with $C_F(x)\geq\tau$ is accepted immediately. A singleton below threshold retains its initial candidate $\hat y^{\mathrm{init}}$ for examination. An empty or two-detection set has no unique initial candidate ($\hat y^{\mathrm{init}}=\bot$) and proceeds to examination. Besides, the Reliability Probe scores the original image and three views with brightness factor 1.10, contrast factor 0.90, and gamma exponent 1.05, respectively. Let $\bar s$ and $\sigma$ be the mean and population standard deviation over these four scores. The relative instability $d_{\mathrm{rob}}(x)=\sigma/\max(|\bar s|,\zeta)$, with $\zeta>0$, enters the detector-evidence state $R_t$ for subsequent inspection.




\textbf{Final performance and inspection effort.}
Figure~\ref{fig:supp_sensitivity} shows how $\alpha$ and $\epsilon$ affect final decisions
and inspection effort with frozen WinCLIP and Qwen3-VL-8B-Instruct.
At fixed $\epsilon=0.05$, increasing $\alpha$ from $0.01$ to $0.10$
reduces the mean number of inspection cycles from $1.96$ to $1.74$.
At $\alpha=0.20$, the mean rises to $2.09$, and both accuracy
and recall decline.
At fixed $\alpha=0.10$, increasing $\epsilon$ from $0.05$ to $0.10$
reduces the mean number of cycles from $1.74$ to $1.48$,
but raises final selective risk from $6.89\%$ to $8.63\%$.
These results support the prespecified defaults
$\alpha=0.10$ and $\epsilon=0.05$.

\subsection{Visual Evidence Assessment}
\label{sec:supp_visual_assessment}

\textbf{Local cues for a deferred claim.}
When a deferred claim lacks adequate spatial cues, we use the
MuSc~\cite{MuSc} anomaly map to guide visual inspection. MuSc evidence is obtained by using mutual scoring.  When both calibrated probabilities are available, we record
$d_{\mathrm{cross}}(x)=|p_F(x)-p_{\mathrm{MuSc}}(x)|$, where
$p_{\mathrm{MuSc}}(x)=g_{\mathrm{MuSc}}(s_{\mathrm{MuSc}}(x))$. A large disagreement motivates examination of the conflicting regions but does not establish which detector is correct; agreement alone is likewise insufficient for acceptance. They become admissible local evidence only after the corresponding visual findings have been reviewed. At a decision point, the available detector's claim
is summarized by
\[
R_t =
\bigl(
p_F(x), C_F(x), \Gamma_\alpha(x),
d_{\mathrm{rob},t},
p_{\mathrm{MuSc},t},
d_{\mathrm{cross},t}
\bigr).
\]

The entries retain their distinct evidential roles
rather than being collapsed into a new anomaly score.

\textbf{Observer and Judge.}
The Observer receives the original image and the available localization maps. For each suspicious region, it records the location, visible attributes, and limits of visibility. It reports possible defect and benign explanations separately from these observations. The Judge checks each description against the same images, manufacturing context $(c,p)$, and detector-evidence state $R_t$. It assigns \texttt{support}, \texttt{contradict}, or \texttt{unresolved} with its visible basis, gives a provisional label $\tilde y_t\in\mathcal Y\cup\{\bot\}$, and records detector conflicts and outstanding evidence requests. Reviewed findings, their status and provenance, and outstanding evidence requests enter $E_t$. The execution record $H_t$ retains raw outputs and attempts.

\textbf{Adjustor and focused crop.}
For a disputed finding, the Adjustor states the question, the proposed observation or test, and the evidence expected to distinguish the competing explanations. For focused visual review, the Judge supplies the region center in normalized full-image coordinates. A crop spanning approximately one-third of the original width and height is shifted within the image boundaries and enlarged threefold using bicubic interpolation. The Observer and Judge receive the crop alongside the original inputs and issue-specific instructions. If the explanations remain testable, the Adjustor may propose a paired Counterfactual verification.

\subsection{Paired Counterfactual Verification}
\label{sec:supp_counterfactual}

\textbf{Prespecifying the intervention and control.}
Before either edit is generated or scored, the Adjustor records the competing explanations, the intervention and control masks $M_t^{\mathrm{int}}$ and $M_t^{\mathrm{ctl}}$, the editing instructions, the preservation constraints, and the expected response direction. The intervention repairs the disputed structure. The control receives a comparable edit to a nearby intact region, leaving the disputed structure in place. The same repair test applies to a suspected missed defect. Texture and brightness are matched by visual assessment. The two regions are expanded to equal normalized area while retaining their original contents. Both must fit inside the image without overlap. If no credible control exists, the challenge is recorded as untestable.

\textbf{Checking the edits before rescoring.}
Both edits use the same editor and matched settings. The generated images are resized to the original dimensions, with original pixels copied outside each mask. Programmatic checks and visual review assess dimensions, masks, coordinates, changes outside the masks, completion of the requested edits, preservation of geometry and texture, artifacts, and retention of the disputed structure in the control. The pair receives an edit-quality status $q_t^{\mathrm{edit}}$ of \texttt{pass}, \texttt{fail}, or \texttt{uncertain} with a recorded reason. Only a pair marked \texttt{pass} proceeds to detector reevaluation.

\textbf{Measuring the paired response.}
The same frozen detector, ModelAdapter, preprocessing, product context, and reference conditions apply to the original image and both edits. The detector's native output determines the response definition before the edited images are scored. The same definition is used for the pair and all its perturbation checks.

With a native anomaly map, let $r_{t,a}^{v}$ be the mean response in mask $M_t^a$ on the detector-map grid, for $a\in\{\mathrm{int},\mathrm{ctl}\}$ and $v\in\{\mathrm{orig},\mathrm{int},\mathrm{ctl}\}$. Each edit is compared with the original in its own mask. The local reduction and paired effect are
\begin{align}
\Delta_t^a &= r_{t,a}^{\mathrm{orig}}-r_{t,a}^{a},
\label{eq:supp_response_reduction}\\
\delta_t^{\mathrm{CF}} &= \Delta_t^{\mathrm{int}}-\Delta_t^{\mathrm{ctl}}.
\label{eq:supp_paired_effect}
\end{align}
For a detector with image-level scores only, the corresponding global effect is
\begin{equation}
\begin{aligned}
\delta_{t,\mathrm{global}}^{\mathrm{CF}}
 &= (s_t^{\mathrm{orig}}-s_t^{\mathrm{int}})\\
 &\quad -(s_t^{\mathrm{orig}}-s_t^{\mathrm{ctl}}).
\end{aligned}
\end{equation}
In either branch, a positive effect means that the intervention reduced the detector response more than the matched control.

\textbf{Stability and admissible evidence.}
Identical mild perturbations are applied to the three images using the same response definition. We summarize the paired responses by their mean and standard deviation. A sign change or a zero response makes the result inconclusive. A consistently opposite sign fails to support the expected direction. The Observer documents the visual changes. The Judge checks the expected response against the measured effect and considers visible artifacts or excessive smoothing. Only a reviewed, admissible result can support a policy decision. A positive, perturbation-stable response alone cannot establish a defect.

\subsection{Evidence-Based Decision Policy}
\label{sec:supp_decision_policy}

\textbf{Execution limits.}
The fixed policy reads the initial candidate $\hat y^{\mathrm{init}}$, detector-evidence state $R_t$, reviewed evidence $E_t$, execution history $H_t$, and inspection cycle $t$. Initial screening is indexed by $t=1$, followed by at most two visual inspection cycles, $t\in\{2,3\}$. Each visual cycle permits at most one paired counterfactual challenge. If an edit fails its quality checks or remains uncertain, it may be regenerated once within the same cycle. Failed attempts remain in $H_t$. Invalid or inconclusive pairs supply no admissible counterfactual evidence.

\textbf{Action order at each decision point.}
\begin{enumerate}
\item \textbf{Accept a supported detection output.}
At $t=1$, $\operatorname{accept}(y)$ is available only for the singleton detection $y$ that passes the gate in Sec.~\ref{sec:supp_claim_triage}. After visual review, acceptance requires a definite prediction $y$, supported findings relevant to $y$, explicit resolution of all material conflicts, and no outstanding request needed to establish $y$. Whenever $\Gamma_\alpha(x)\ne\{y\}$, acceptance additionally requires targeted local review or a valid paired test, together with explicit visual justification. This resolves an empty or two-detection set, or corrects a different singleton. If a paired counterfactual test supports an abnormal detection output, edit validity, visual review, and the paired response must jointly support that conclusion. Detector disagreement, the Judge's confidence, or a score change alone cannot authorize a correction. Acceptance returns $\hat y=y$ and stops inspection.
\item \textbf{Acquire evidence for an outstanding question.}
If acceptance is not yet justified, $\operatorname{acquire}(\mathcal P)$ selects an eligible operation. First obtain missing localization cues, then request focused visual re-examination, and finally consider a paired challenge when the competing explanations are still testable. Skip an operation if its evidence is already available, its prerequisites are unmet, or the execution limits preclude it.
\item \textbf{Abstain when no eligible action remains.}
If no detection output meets the acceptance conditions and no eligible operation remains, the policy selects $\operatorname{abstain}$ and returns $\hat y=\bot$. This includes the case in which the evidence is still insufficient at the end of $t=3$.
\end{enumerate}

\section{Experimental Implementation Details}
\label{sec:supp_implementation}

\subsection{Models and Execution Environment}
\label{sec:supp_models}

Local inference uses a server equipped with six NVIDIA GeForce
RTX 4090 GPUs. The main comparisons use Qwen3-VL-Plus through
its API. With WinCLIP fixed, the MLLM substitution experiment compares
Qwen3-VL-Plus, Qwen3-VL-8B-Instruct, GPT-5.6-sol, and GPT-6.1-sol.
The component,
counterfactual, and policy ablations use locally deployed
Qwen3-VL-8B-Instruct.
OpenAI \texttt{gpt-image-2} generates the intervention and
matched-control images for paired counterfactual verification.
Harness-AD keeps the base detector and its normality memory
frozen throughout evaluation.

\subsection{Benchmark and Baseline Configurations}
\label{sec:supp_baselines}

We follow the MTD continual appearance drift protocol of
DINOSaur~\cite{DinoSa}. Using the same 701 evaluation images as the
originals for all three drift types, we construct ten tasks of
increasing distortion intensity for each of Color, Blur, and Geometric
drift, yielding 30 evaluation tasks in total. All methods use the same pre-generated evaluation images,
with no additional random drift transformations during
evaluation, while retaining their input resizing and normalization.
DNE~\cite{DNE}, IUF~\cite{IUF}, UCAD~\cite{UCAD}, and DINOSaur
follow their continual-learning configurations in the benchmark,
with model or memory updates restricted to the permitted
training data. Standalone WinCLIP~\cite{WinCLIP},
AA-CLIP~\cite{AA-CLIP}, AnomalyCLIP~\cite{AnomalyCLIP}, and
PatchCore~\cite{PatchCore} retain their detector-specific
inference procedures.

Triad~\cite{Triad} uses its official prompt and frozen
checkpoint. AnomalyGPT~\cite{AnomalyGPT} uses its official
checkpoint and anomaly-detection prompt, without additional
normal reference images. Their outputs are converted to
image-level decisions for metric computation.
DeepSeek Harness~\cite{DeepSeekHarness} uses the official SDK
and native agent loop with Qwen3-VL-8B-Instruct. Each image is
processed in an independent session with a fixed industrial
anomaly-detection query, and execution traces are retained
to audit tool use.
Harness-1~\cite{Harness1} is evaluated through a text-based
adaptation: Qwen3-VL-8B-Instruct describes the input image,
and the released Harness-1 checkpoint receives this description
together with task-specific instructions.
The comparison standardizes evaluation images and drift tasks
while retaining the specified training and inference procedures
of each method.

\subsection{Metric Definitions and Realized Cost}
\label{sec:supp_metrics}

Per-task metrics are averaged over the ten tasks within each
appearance shift. Accuracy is evaluated over all input images,
with abstentions counted as errors. Anomalous abstentions
also count as recall misses. Coverage is the fraction of inputs
receiving a final automatic label, selective risk is the error
rate among these decisions, and abstention rate is one minus
coverage. Specificity and false-positive rate use all normal
samples, including abstentions, as their denominator.
Table~\ref{tab:supp_random_seeds} reports accuracy, recall, and
abstention rate across random seeds for each shift.
The forced-decision comparison follows the same inspection
trajectory as Harness-AD and replaces terminal abstention
with the current candidate detection output, without additional verification.
Detector, multimodal-model, and editor calls are reported per
input image, separately from the inspection-cycle limit.
Runtime includes failed attempts and review.

\begin{table}[t]
\centering
\caption{Reported random-seed results (\%). Abst. denotes abstention rate. Values are the mean ± sample standard deviation across five seeds (42–46), in percent. }
\label{tab:supp_random_seeds}
\begingroup
\small
\setlength{\tabcolsep}{4pt}
\renewcommand{\arraystretch}{1.15}
\begin{tabular*}{\columnwidth}{@{\extracolsep{\fill}}lccc@{}}
\toprule
Shift & ACC & Recall & Abst. \\
\midrule
Color & $91.93\pm3.28$ & $87.32\pm5.66$ & $2.51\pm1.73$ \\
Blur & $88.57\pm3.57$ & $84.71\pm6.25$ & $4.30\pm2.18$ \\
Geometric & $93.01\pm3.45$ & $90.58\pm4.92$ & $2.17\pm1.69$ \\
\midrule
Overall & $\mathbf{91.17\pm3.33}$ & $\mathbf{87.54\pm5.37}$ & $\mathbf{3.00\pm1.76}$ \\
\bottomrule
\end{tabular*}
\endgroup
\end{table}

\section{Detailed Results across Drift Tasks}
\label{sec:supp_task_results}

\subsection{Task-Level Evaluation}
\label{sec:supp_task_protocol}

The main paper reports performance averaged over ten tasks for
each drift type. We compare WinCLIP and PatchCore with their respective Harness-AD variants
under Color (Table~\ref{tab:supp_tasks_color}), Blur (Table~\ref{tab:supp_tasks_blur}),
and Geometric drift (Table~\ref{tab:supp_tasks_geometric}). Within each drift type,
distortion intensity increases from Task~01 to Task~10.
Alongside the detection metrics, we report abstention rate,
decision coverage, and selective risk. These measures show how
often the system returns a detection output and how often an accepted detection
is incorrect as drift intensity increases.

\textbf{Performance under increasing blur.}
\label{sec:supp_drift_behavior}
Across the ten Blur tasks, Harness-AD improves the mean recall
of frozen WinCLIP from 26.12\% to 84.19\% (main-paper Table~1).
The task-level results show how this configuration behaves as
blur intensifies. From Task~01 to Task~10, its recall falls
from 90.79\% to 72.70\%, while selective risk rises from
6.44\% to 13.83\% (Table~\ref{tab:supp_tasks_blur}).
With PatchCore as the frozen detector, recall remains between
90.79\% and 92.43\% across the same tasks.

\section{Sensitivity to the Source Data Split}
\label{sec:supp_random_seeds}

We evaluate Harness-AD (WinCLIP) with Qwen3-VL-8B-Instruct using
five seeds (42, 43, 44, 45, and 46). For each seed, we randomly
partition the same 200 source images into a fitting set
$\mathcal D_{\mathrm{fit}}$ and a calibration set
$\mathcal D_{\mathrm{cal}}$, each containing 100 images.
All five runs use the same 701 evaluation images and their
pre-generated drift variants. We rerun evaluation for each source split, allowing the samples
that require visual review or paired counterfactual verification
to vary. Detector features, the MuSc configuration, prompts,
decision and counterfactual verification rules, and the MLLM
temperature (zero) are fixed across runs. The APIs did not expose
generation seeds, so the reported variation may also include
run-to-run differences in MLLM and editor outputs.

For each seed, we compute each metric from the final predictions
for each task. We then take the arithmetic mean over the ten tasks
within each drift type and over all 30 tasks for the Overall row.
Table~\ref{tab:supp_random_seeds} reports the mean and sample
standard deviation of these values across the five seeds.

\begin{table*}[t]
\centering
\caption{Task-level performance under Color drift (\%). We report
results for DINOSaur and for WinCLIP and PatchCore, each evaluated
alone and with Harness-AD. Drift intensity increases from Task~01
to Task~10. Risk denotes the error rate among accepted decisions.}
\label{tab:supp_tasks_color}
\label{tab:supp_task_results}
\begingroup
\CompactTaskTableSetup
\begin{tabular*}{0.86\textwidth}{@{\extracolsep{\fill}}lrrrrrrrrr@{}}
\TaskTableHeader

\TaskModelGroup{DINOSaur}
01 & 85.16 & 88.82 & 79.41 & 83.85 & 82.37 & 17.63 & 0.00 & 100.00 & 14.84 \\
02 & 84.59 & 87.83 & 78.99 & 83.18 & 82.12 & 17.88 & 0.00 & 100.00 & 15.41 \\
03 & 84.74 & 88.16 & 79.06 & 83.36 & 82.12 & 17.88 & 0.00 & 100.00 & 15.26 \\
04 & 83.74 & 86.51 & 78.27 & 82.19 & 81.61 & 18.39 & 0.00 & 100.00 & 16.26 \\
05 & 84.02 & 86.84 & 78.57 & 82.50 & 81.86 & 18.14 & 0.00 & 100.00 & 15.98 \\
06 & 83.17 & 85.20 & 78.01 & 81.45 & 81.61 & 18.39 & 0.00 & 100.00 & 16.83 \\
07 & 82.31 & 84.54 & 76.95 & 80.56 & 80.60 & 19.40 & 0.00 & 100.00 & 17.69 \\
08 & 81.88 & 83.55 & 76.74 & 80.00 & 80.60 & 19.40 & 0.00 & 100.00 & 18.12 \\
09 & 82.03 & 83.88 & 76.81 & 80.19 & 80.60 & 19.40 & 0.00 & 100.00 & 17.97 \\
10 & 80.88 & 81.91 & 75.91 & 78.80 & 80.10 & 19.90 & 0.00 & 100.00 & 19.12 \\

\midrule
\TaskModelGroup{WinCLIP}
01 & 70.19 & 45.72 & 75.96 & 57.08 & 88.92 & 11.08 & 0.00 & 100.00 & 29.81 \\
02 & 70.19 & 46.71 & 75.13 & 57.61 & 88.16 & 11.84 & 0.00 & 100.00 & 29.81 \\
03 & 70.04 & 48.36 & 73.50 & 58.33 & 86.65 & 13.35 & 0.00 & 100.00 & 29.96 \\
04 & 69.90 & 48.36 & 73.13 & 58.22 & 86.40 & 13.60 & 0.00 & 100.00 & 30.10 \\
05 & 69.90 & 53.29 & 70.13 & 60.56 & 82.62 & 17.38 & 0.00 & 100.00 & 30.10 \\
06 & 69.47 & 47.04 & 72.96 & 57.20 & 86.65 & 13.35 & 0.00 & 100.00 & 30.53 \\
07 & 68.90 & 42.76 & 74.71 & 54.39 & 88.92 & 11.08 & 0.00 & 100.00 & 31.10 \\
08 & 68.62 & 39.80 & 76.58 & 52.38 & 90.68 & 9.32  & 0.00 & 100.00 & 31.38 \\
09 & 68.19 & 37.50 & 77.55 & 50.55 & 91.69 & 8.31  & 0.00 & 100.00 & 31.81 \\
10 & 67.76 & 33.88 & 80.47 & 47.69 & 93.70 & 6.30  & 0.00 & 100.00 & 32.24 \\

\midrule
\TaskModelGroup{Harness-AD (WinCLIP)}
01 & 93.87 & 91.45 & 94.24 & 92.82 & 95.72 & 4.28 & 0.29 & 99.71 & 5.87 \\
02 & 93.58 & 90.79 & 94.52 & 92.62 & 95.72 & 4.03 & 0.57 & 99.43 & 5.88 \\
03 & 93.15 & 89.47 & 95.10 & 92.20 & 95.97 & 3.53 & 1.00 & 99.00 & 5.91 \\
04 & 92.87 & 88.82 & 95.41 & 91.99 & 95.97 & 3.27 & 1.14 & 98.86 & 6.06 \\
05 & 92.01 & 86.18 & 96.32 & 90.97 & 96.47 & 2.52 & 1.85 & 98.15 & 6.25 \\
06 & 92.58 & 87.83 & 95.70 & 91.60 & 96.22 & 3.02 & 1.28 & 98.72 & 6.21 \\
07 & 92.44 & 87.83 & 95.02 & 91.28 & 95.97 & 3.53 & 1.00 & 99.00 & 6.63 \\
08 & 92.58 & 88.16 & 95.04 & 91.47 & 95.97 & 3.53 & 0.71 & 99.29 & 6.75 \\
09 & 92.30 & 87.83 & 94.68 & 91.13 & 95.72 & 3.78 & 0.71 & 99.29 & 7.04 \\
10 & 92.44 & 88.16 & 94.37 & 91.16 & 95.72 & 4.03 & 0.43 & 99.57 & 7.16 \\

\midrule
\TaskModelGroup{PatchCore}
01 & 81.17 & 63.82 & 89.81 & 74.62 & 94.46 & 5.54  & 0.00 & 100.00 & 18.83 \\
02 & 80.74 & 63.49 & 88.94 & 74.09 & 93.95 & 6.05  & 0.00 & 100.00 & 19.26 \\
03 & 80.60 & 63.49 & 88.53 & 73.95 & 93.70 & 6.30  & 0.00 & 100.00 & 19.40 \\
04 & 80.03 & 63.49 & 86.94 & 73.38 & 92.70 & 7.30  & 0.00 & 100.00 & 19.97 \\
05 & 80.46 & 63.82 & 87.78 & 73.90 & 93.20 & 6.80  & 0.00 & 100.00 & 19.54 \\
06 & 78.74 & 63.16 & 83.84 & 72.05 & 90.68 & 9.32  & 0.00 & 100.00 & 21.26 \\
07 & 76.60 & 62.50 & 79.17 & 69.85 & 87.41 & 12.59 & 0.00 & 100.00 & 23.40 \\
08 & 75.32 & 62.17 & 76.52 & 68.60 & 85.39 & 14.61 & 0.00 & 100.00 & 24.68 \\
09 & 74.18 & 61.84 & 74.31 & 67.50 & 83.63 & 16.37 & 0.00 & 100.00 & 25.82 \\
10 & 72.47 & 61.18 & 71.26 & 65.84 & 81.11 & 18.89 & 0.00 & 100.00 & 27.53 \\

\midrule
\TaskModelGroup{Harness-AD (PatchCore)}
01 & 94.58 & 91.78 & 95.88 & 93.78 & 96.73 & 3.02 & 1.00 & 99.00 & 4.47  \\
02 & 93.15 & 88.82 & 95.74 & 92.15 & 96.47 & 3.02 & 1.00 & 99.00 & 5.91  \\
03 & 91.16 & 84.54 & 95.90 & 89.86 & 96.22 & 2.77 & 1.43 & 98.57 & 7.53  \\
04 & 90.73 & 83.88 & 95.51 & 89.32 & 95.97 & 3.02 & 1.57 & 98.43 & 7.83  \\
05 & 88.30 & 76.97 & 97.50 & 86.03 & 96.98 & 1.51 & 2.14 & 97.86 & 9.77  \\
06 & 90.58 & 82.57 & 96.54 & 89.01 & 96.73 & 2.27 & 1.57 & 98.43 & 7.97  \\
07 & 88.73 & 80.26 & 95.31 & 87.14 & 95.21 & 3.02 & 2.00 & 98.00 & 9.46  \\
08 & 88.16 & 80.26 & 93.85 & 86.52 & 94.21 & 4.03 & 1.85 & 98.15 & 10.17 \\
09 & 88.87 & 82.24 & 93.98 & 87.72 & 93.95 & 4.03 & 1.85 & 98.15 & 9.45  \\
10 & 87.45 & 80.26 & 92.78 & 86.07 & 92.95 & 4.79 & 2.00 & 98.00 & 10.77 \\

\bottomrule
\end{tabular*}
\endgroup
\end{table*}

\begin{table*}[t]
\centering
\caption{Task-level performance under Blur drift (\%). We report
results for DINOSaur and for WinCLIP and PatchCore, each evaluated
alone and with Harness-AD. Drift intensity increases from Task~01
to Task~10. Risk denotes the error rate among accepted decisions.}
\label{tab:supp_tasks_blur}
\begingroup
\CompactTaskTableSetup
\begin{tabular*}{0.86\textwidth}{@{\extracolsep{\fill}}lrrrrrrrrr@{}}
\TaskTableHeader

\TaskModelGroup{DINOSaur}
01 & 85.59 & 76.97 & 88.30 & 82.25 & 92.19 & 7.81  & 0.00 & 100.00 & 14.41 \\
02 & 85.02 & 75.00 & 88.72 & 81.28 & 92.70 & 7.30  & 0.00 & 100.00 & 14.98 \\
03 & 83.74 & 72.04 & 88.31 & 79.35 & 92.70 & 7.30  & 0.00 & 100.00 & 16.26 \\
04 & 84.17 & 73.03 & 88.45 & 80.00 & 92.70 & 7.30  & 0.00 & 100.00 & 15.83 \\
05 & 82.31 & 69.74 & 86.89 & 77.37 & 91.94 & 8.06  & 0.00 & 100.00 & 17.69 \\
06 & 80.74 & 67.11 & 85.36 & 75.14 & 91.18 & 8.82  & 0.00 & 100.00 & 19.26 \\
07 & 79.17 & 64.47 & 83.76 & 72.86 & 90.43 & 9.57  & 0.00 & 100.00 & 20.83 \\
08 & 78.46 & 62.50 & 83.70 & 71.56 & 90.68 & 9.32  & 0.00 & 100.00 & 21.54 \\
09 & 78.03 & 60.86 & 84.09 & 70.61 & 91.18 & 8.82  & 0.00 & 100.00 & 21.97 \\
10 & 76.03 & 58.55 & 80.91 & 67.94 & 89.42 & 10.58 & 0.00 & 100.00 & 23.97 \\

\midrule
\TaskModelGroup{WinCLIP}
01 & 70.61 & 46.38 & 76.63 & 57.79 & 89.17 & 10.83 & 0.00 & 100.00 & 29.39 \\
02 & 68.76 & 42.11 & 74.85 & 53.89 & 89.17 & 10.83 & 0.00 & 100.00 & 31.24 \\
03 & 66.90 & 37.50 & 73.08 & 49.57 & 89.42 & 10.58 & 0.00 & 100.00 & 33.10 \\
04 & 65.19 & 32.89 & 71.43 & 45.05 & 89.92 & 10.08  & 0.00 & 100.00 & 34.81 \\
05 & 62.20 & 26.32 & 66.12 & 37.65 & 89.67 & 10.33 & 0.00 & 100.00 & 37.80 \\
06 & 63.20 & 26.32 & 70.18 & 38.28 & 91.44 & 8.56  & 0.00 & 100.00 & 36.80 \\
07 & 61.34 & 19.08 & 69.88 & 29.97 & 93.70 & 6.30  & 0.00 & 100.00 & 38.66 \\
08 & 60.49 & 14.80 & 71.43 & 24.52 & 95.47 & 4.53  & 0.00 & 100.00 & 39.51 \\
09 & 59.06 & 10.20 & 68.89 & 17.77 & 96.47 & 3.53  & 0.00 & 100.00 & 40.94 \\
10 & 58.20 & 5.59  & 73.91 & 10.40 & 98.49 & 1.51  & 0.00 & 100.00 & 41.80 \\

\midrule
\TaskModelGroup{Harness-AD (WinCLIP)}
01 & 93.30 & 90.79 & 93.56 & 92.15 & 95.21 & 4.79 & 0.29 & 99.71 & 6.44  \\
02 & 92.87 & 90.46 & 92.91 & 91.67 & 94.71 & 5.29 & 0.29 & 99.71 & 6.87  \\
03 & 92.01 & 89.80 & 91.92 & 90.85 & 93.70 & 6.05 & 0.57 & 99.43 & 7.46  \\
04 & 90.87 & 88.16 & 91.16 & 89.63 & 92.95 & 6.55 & 0.86 & 99.14 & 8.35  \\
05 & 90.44 & 88.82 & 89.11 & 88.96 & 91.69 & 8.31 & 0.43 & 99.57 & 9.17  \\
06 & 89.02 & 85.53 & 90.28 & 87.84 & 91.69 & 7.05 & 1.57 & 98.43 & 9.57  \\
07 & 86.59 & 81.25 & 89.82 & 85.32 & 90.68 & 7.05 & 2.85 & 97.15 & 10.87 \\
08 & 84.88 & 78.29 & 89.81 & 83.66 & 89.92 & 6.80 & 3.71 & 96.29 & 11.85 \\
09 & 83.59 & 75.99 & 89.53 & 82.21 & 89.42 & 6.80 & 4.42 & 95.58 & 12.54 \\
10 & 81.74 & 72.70 & 88.76 & 79.93 & 88.66 & 7.05 & 5.14 & 94.86 & 13.83 \\

\midrule
\TaskModelGroup{PatchCore}
01 & 82.17 & 75.33 & 82.08 & 78.56 & 87.41 & 12.59 & 0.00 & 100.00 & 17.83 \\
02 & 79.74 & 71.71 & 79.56 & 75.43 & 85.89 & 14.11 & 0.00 & 100.00 & 20.26 \\
03 & 77.75 & 67.43 & 78.24 & 72.44 & 85.64 & 14.36 & 0.00 & 100.00 & 22.25 \\
04 & 76.18 & 64.14 & 77.08 & 70.02 & 85.39 & 14.61 & 0.00 & 100.00 & 23.82 \\
05 & 72.75 & 56.58 & 74.46 & 64.30 & 85.14 & 14.86 & 0.00 & 100.00 & 27.25 \\
06 & 73.75 & 59.21 & 75.00 & 66.18 & 84.89 & 15.11 & 0.00 & 100.00 & 26.25 \\
07 & 72.47 & 56.58 & 73.82 & 64.06 & 84.63 & 15.37 & 0.00 & 100.00 & 27.53 \\
08 & 71.04 & 54.93 & 71.67 & 62.20 & 83.38 & 16.62 & 0.00 & 100.00 & 28.96 \\
09 & 70.61 & 52.96 & 71.88 & 60.98 & 84.13 & 15.87 & 0.00 & 100.00 & 29.39 \\
10 & 69.61 & 50.99 & 70.78 & 59.27 & 83.88 & 16.12 & 0.00 & 100.00 & 30.39 \\

\midrule
\TaskModelGroup{Harness-AD (PatchCore)}
01 & 94.29 & 91.12 & 95.52 & 93.27 & 96.73 & 3.27 & 0.71 & 99.29 & 5.03 \\
02 & 94.01 & 90.79 & 95.50 & 93.09 & 96.47 & 3.27 & 0.71 & 99.29 & 5.32 \\
03 & 94.15 & 90.79 & 95.50 & 93.09 & 96.73 & 3.27 & 0.57 & 99.43 & 5.31 \\
04 & 94.58 & 91.12 & 96.18 & 93.58 & 97.23 & 2.77 & 0.71 & 99.29 & 4.74 \\
05 & 94.86 & 91.78 & 96.21 & 93.94 & 97.23 & 2.77 & 0.71 & 99.29 & 4.45 \\
06 & 94.58 & 91.78 & 95.88 & 93.78 & 96.73 & 3.02 & 0.57 & 99.43 & 4.88 \\
07 & 94.01 & 91.78 & 94.58 & 93.16 & 95.72 & 4.03 & 0.57 & 99.43 & 5.45 \\
08 & 94.01 & 92.43 & 94.30 & 93.36 & 95.21 & 4.28 & 0.57 & 99.43 & 5.45 \\
09 & 94.15 & 92.43 & 94.61 & 93.51 & 95.47 & 4.03 & 0.43 & 99.57 & 5.44 \\
10 & 93.30 & 91.78 & 93.62 & 92.69 & 94.46 & 4.79 & 0.43 & 99.57 & 6.30 \\

\bottomrule
\end{tabular*}
\endgroup
\end{table*}

\begin{table*}[t]
\centering
\caption{Task-level performance under Geometric drift (\%). We report
results for DINOSaur and for WinCLIP and PatchCore, each evaluated
alone and with Harness-AD. Drift intensity increases from Task~01
to Task~10. Risk denotes the error rate among accepted decisions.}
\label{tab:supp_tasks_geometric}
\begingroup
\CompactTaskTableSetup
\begin{tabular*}{0.86\textwidth}{@{\extracolsep{\fill}}lrrrrrrrrr@{}}
\TaskTableHeader

\TaskModelGroup{DINOSaur}
01 & 58.63 & 10.53 & 64.00 & 18.08 & 95.47 & 4.53 & 0.00 & 100.00 & 41.37 \\
02 & 57.77 & 8.55 & 59.09 & 14.94 & 95.47 & 4.53 & 0.00 & 100.00 & 42.23 \\
03 & 57.63 & 7.57 & 58.97 & 13.41 & 95.97 & 4.03 & 0.00 & 100.00 & 42.37 \\
04 & 57.06 & 6.25 & 54.29 & 11.21 & 95.97 & 4.03 & 0.00 & 100.00 & 42.94 \\
05 & 57.35 & 6.58 & 57.14 & 11.80 & 96.22 & 3.78 & 0.00 & 100.00 & 42.65 \\
06 & 56.49 & 4.28 & 48.15 & 7.85  & 96.47 & 3.53 & 0.00 & 100.00 & 43.51 \\
07 & 56.21 & 3.29 & 43.48 & 6.12  & 96.73 & 3.27 & 0.00 & 100.00 & 43.79 \\
08 & 56.35 & 3.62 & 45.83 & 6.71  & 96.73 & 3.27 & 0.00 & 100.00 & 43.65 \\
09 & 55.92 & 2.30 & 36.84 & 4.33  & 96.98 & 3.02 & 0.00 & 100.00 & 44.08 \\
10 & 55.49 & 0.99 & 21.43 & 1.89  & 97.23 & 2.77 & 0.00 & 100.00 & 44.51 \\

\midrule
\TaskModelGroup{WinCLIP}
01 & 68.47 & 43.09 & 73.18 & 54.24 & 87.91 & 12.09 & 0.00 & 100.00 & 31.53 \\
02 & 68.05 & 43.75 & 71.51 & 54.29 & 86.65 & 13.35 & 0.00 & 100.00 & 31.95 \\
03 & 66.76 & 45.39 & 67.32 & 54.22 & 83.12 & 16.88 & 0.00 & 100.00 & 33.24 \\
04 & 65.76 & 45.72 & 64.95 & 53.67 & 81.11 & 18.89 & 0.00 & 100.00 & 34.24 \\
05 & 64.05 & 49.34 & 60.48 & 54.35 & 75.31 & 24.69 & 0.00 & 100.00 & 35.95 \\
06 & 64.34 & 46.05 & 61.95 & 52.83 & 78.34 & 21.66 & 0.00 & 100.00 & 35.66 \\
07 & 63.20 & 44.08 & 60.36 & 50.95 & 77.83 & 22.17 & 0.00 & 100.00 & 36.80 \\
08 & 63.05 & 43.09 & 60.37 & 50.29 & 78.34 & 21.66 & 0.00 & 100.00 & 36.95 \\
09 & 61.77 & 42.11 & 58.18 & 48.85 & 76.83 & 23.17 & 0.00 & 100.00 & 38.23 \\
10 & 60.91 & 40.79 & 56.88 & 47.51 & 76.32 & 23.68 & 0.00 & 100.00 & 39.09 \\

\midrule
\TaskModelGroup{Harness-AD (WinCLIP)}
01 & 95.15 & 95.07 & 94.75 & 94.91 & 95.21 & 4.03 & 0.43 & 99.57 & 4.44 \\
02 & 94.29 & 93.09 & 94.97 & 94.02 & 95.21 & 3.78 & 0.71 & 99.29 & 5.03 \\
03 & 93.44 & 91.12 & 94.86 & 92.95 & 95.21 & 3.78 & 0.71 & 99.29 & 5.89 \\
04 & 92.72 & 89.47 & 94.77 & 92.05 & 95.21 & 3.78 & 0.86 & 99.14 & 6.47 \\
05 & 91.44 & 86.51 & 94.95 & 90.53 & 95.21 & 3.53 & 1.14 & 98.86 & 7.50 \\
06 & 91.58 & 86.84 & 94.96 & 90.72 & 95.21 & 3.53 & 1.14 & 98.86 & 7.36 \\
07 & 90.58 & 84.87 & 94.85 & 89.58 & 94.96 & 3.53 & 1.28 & 98.72 & 8.24 \\
08 & 89.87 & 83.22 & 95.11 & 88.77 & 94.96 & 3.27 & 1.57 & 98.43 & 8.70 \\
09 & 89.44 & 82.24 & 95.06 & 88.18 & 94.96 & 3.27 & 1.57 & 98.43 & 9.13 \\
10 & 88.87 & 80.59 & 95.33 & 87.34 & 95.21 & 3.02 & 1.71 & 98.29 & 9.58 \\

\midrule
\TaskModelGroup{PatchCore}
01 & 82.17 & 70.72 & 85.66 & 77.48 & 90.93 & 9.07 & 0.00 & 100.00 & 17.83 \\
02 & 76.89 & 65.79 & 77.52 & 71.17 & 85.39 & 14.61 & 0.00 & 100.00 & 23.11 \\
03 & 72.18 & 59.21 & 71.71 & 64.86 & 82.12 & 17.88 & 0.00 & 100.00 & 27.82 \\
04 & 71.18 & 54.61 & 72.17 & 62.17 & 83.88 & 16.12 & 0.00 & 100.00 & 28.82 \\
05 & 60.91 & 43.75 & 56.36 & 49.26 & 74.06 & 25.94 & 0.00 & 100.00 & 39.09 \\
06 & 63.91 & 47.37 & 60.76 & 53.23 & 76.57 & 23.43 & 0.00 & 100.00 & 36.09 \\
07 & 61.48 & 43.75 & 57.33 & 49.63 & 75.06 & 24.94 & 0.00 & 100.00 & 38.52 \\
08 & 60.34 & 47.70 & 54.92 & 51.06 & 70.03 & 29.97 & 0.00 & 100.00 & 39.66 \\
09 & 59.49 & 42.43 & 54.20 & 47.60 & 72.54 & 27.46 & 0.00 & 100.00 & 40.51 \\
10 & 58.77 & 40.13 & 53.28 & 45.78 & 73.05 & 26.95 & 0.00 & 100.00 & 41.23 \\

\midrule
\TaskModelGroup{Harness-AD (PatchCore)}
01 & 95.44 & 93.42 & 96.93 & 95.14 & 96.98 & 2.27 & 0.43 & 99.57 & 4.15 \\
02 & 94.86 & 92.43 & 96.23 & 94.30 & 96.73 & 2.77 & 0.43 & 99.57 & 4.73 \\
03 & 94.44 & 91.12 & 96.18 & 93.58 & 96.98 & 2.77 & 0.29 & 99.71 & 5.29 \\
04 & 94.86 & 91.45 & 96.86 & 94.08 & 97.48 & 2.27 & 0.29 & 99.71 & 4.86 \\
05 & 94.01 & 89.14 & 96.79 & 92.81 & 97.73 & 2.27 & 0.29 & 99.71 & 5.72 \\
06 & 93.87 & 91.12 & 94.86 & 92.95 & 95.97 & 3.78 & 0.29 & 99.71 & 5.87 \\
07 & 93.72 & 90.79 & 94.52 & 92.62 & 95.97 & 4.03 & 0.14 & 99.86 & 6.14 \\
08 & 93.87 & 91.12 & 94.54 & 92.80 & 95.97 & 4.03 & 0.14 & 99.86 & 6.00 \\
09 & 93.87 & 91.78 & 93.94 & 92.85 & 95.47 & 4.53 & 0.14 & 99.86 & 6.00 \\
10 & 93.01 & 91.78 & 92.69 & 92.23 & 93.95 & 5.54 & 0.57 & 99.43 & 6.46 \\

\bottomrule
\end{tabular*}
\endgroup
\end{table*}


\onecolumn
\begingroup
\vsize=\textheight
\raggedbottom

\section{Case Studies: Prompts and Outputs}
\label{sec:supp_case_studies}

Three cases from the Color shift illustrate how Harness-AD reaches
different decisions. Case~A ends at the initial acceptance gate.
Case~B follows a suspected surface mark from the first visual
inspection to a focused crop. Case~C ends
in abstention
despite the Judge's confident proposal of a normal prediction. We present role prompt templates, selected recorded outputs, and policy decisions in execution order. In Case~B, braces in the focused-review instructions denote fields populated from the first inspection.

\subsection{Case A. Direct acceptance at the initial gate}
  \textbf{Sample.}\enspace
  MTD/color/task\_05/test/MT\_Blowhole/exp1\_num\_108889.png%
\begin{InspectionPrompt}{A}{Calibrated Claim Triage ($t=1$) /
Initial gate output}
\CaseRecord{%

  \par\noindent
  \textbf{Gate decision.}\enspace
  The detection set contains only \texttt{abnormal}. The calibrated
  confidence of $0.9947$ exceeds the fitted threshold of $0.8513$.
  The gate accepts the claim at $t=1$, before visual inspection.%
}

\begin{lstlisting}[style=InspectionPayload]
Action: accept  |  Prediction: abnormal  |  Reason: singleton_selective_gate
\end{lstlisting}
\end{InspectionPrompt}

\subsection{Case B. Acceptance after focused visual inspection}
  \textbf{Sample.}\enspace
  MTD/color/task\_05/test/MT\_Free/exp6\_num\_255822.png%
\begin{InspectionPrompt}{B}{Calibrated Claim Triage ($t=1$) /
Decision Policy output}
\CaseRecord{

\textbf{Policy decision.}\enspace
The initial detection set is empty. The policy requests MuSc
verification and proceeds to visual inspection.}

\begin{lstlisting}[style=InspectionPayload]
Action: verify  |  Tool: musc  |  Result action: escalate
\end{lstlisting}
\end{InspectionPrompt}

\begin{InspectionPrompt}[phantom={\hypertarget{s5-observer-prompt}{}}]{B}%
{First visual inspection ($t=2$) / Observer prompt and output}

\CaseRecord{\textbf{Observer prompt.}\enspace
The Observer examines the original image and its per-image
normalized MuSc heatmap.}

\begin{lstlisting}[style=InspectionPayload]
Observer: report localized visual evidence only.
Compare the hotspot with the original texture, describe evidence for and against the detector signal, and explain ambiguity.
Return only JSON
{
  "captions": ["localized observation"],
  "conflict_review": "visible agreement/disagreement with the detector",
  "confidence": 0.0
}.
\end{lstlisting}

\CaseRecord{\textbf{Observer output: caption 1.}\enspace
Localized vertical striations across the entire tile surface,
consistent with post-sintering grinding; no discontinuous breaks
or missing material at tile edges; faint irregular dark line near
center-left appears aligned with striation direction and lacks
sharp termination---suggestive of a shallow scratch rather than
a crack.}

\CaseRecord{\textbf{Observer output: caption 2.}\enspace
Heatmap hotspot (red-orange region) overlaps a zone of slightly
increased local roughness in the original image, but the
underlying texture remains continuous; adjacent blue regions
correspond to areas with similar striation density, indicating
the heatmap response may reflect minor variation in grinding
depth or illumination rather than structural defect.}

\begin{lstlisting}[style=InspectionPayload]
Conflict review: visible disagreement with the detector  |  Confidence: 0.38
\end{lstlisting}
\end{InspectionPrompt}

\begin{InspectionPrompt}[phantom={\hypertarget{s5-judge-prompt}{}}]{B}%
{First visual inspection ($t=2$) / Judge prompt and output}

\CaseRecord{\textbf{Judge prompt.}}

\begin{lstlisting}[style=InspectionPayload]
Judge: independently determine normal, abnormal or uncertain from the images.
Check every Observer caption and separately check its conflict review against the images.
Explain any detector override with specific visible evidence.
Provide a full-original normalized center for any localizable disputed region, including when you disagree with the detector.
Return JSON:
{
  "prediction": "normal|abnormal|uncertain",
  "confidence": 0.0,
  "checks": [
    {
      "index": 0,
      "status": "support|contradict|unresolved",
      "reason": "..."
    }
  ],
  "observer_review_status": "support|contradict|unresolved",
  "conflict_reason": "why the Observer explanation is or is not supported",
  "detector_resolution": "resolved|unresolved",
  "visual_basis": "specific visible finding, location, and why it resolves or leaves open the detector signal",
  "evidence_needed": "none|crop|new_acquisition",
  "center_xy": [0.5, 0.5]
}.
Use null center if unlocalizable.
Judge the Observer explanation separately from whether YOU can resolve the detector evidence.
Resolved requires concrete visible evidence for your own prediction, including a visible benign explanation for a normal release.
Required caption indices: [0, 1].
\end{lstlisting}

\CaseRecord{\textbf{Judge output: check on caption 1
(\texttt{support}).}\enspace
The vertical striations are uniform, parallel, and span the full
height of the tile---characteristic of post-sintering surface
grinding. The faint irregular dark line near center-left
(approx.\ x=0.28, y=0.52) is continuous with adjacent striations,
shows no branching, no shadowing indicative of depth, and lacks
sharp termini or offset---consistent with a shallow scratch or
minor tool mark, not a crack. Edge integrity is intact: tile
perimeter is fully visible with no chipping or missing material.}

\CaseRecord{\textbf{Judge output: check on caption 2
(\texttt{support}).}\enspace
The heatmap hotspot (red-orange, centered
\textasciitilde{}[0.52, 0.48]) corresponds to a region where
striation contrast is slightly higher due to local illumination
angle or minor variation in grinding pressure---not discontinuity.
The underlying grayscale image shows no break in texture; adjacent
blue regions (e.g., top-left, bottom-right) have comparable
striation density but lower intensity due to shading, confirming
the heatmap response is likely driven by photometric variation
rather than structural anomaly.}

\CaseRecord{\textbf{Judge output: visual basis.}\enspace
In the original image, all vertical lines are continuous across
the field of view; no line terminates abruptly, branches, or
shows differential shadowing (indicating depth). The central
`dark line' at [0.28, 0.52] follows the same orientation and
width as neighboring striations and fades gradually---no
step-change in brightness or edge sharpness expected for a crack.
Illumination gradient from left (brighter) to right (darker)
explains regional intensity differences in both original and
heatmap without invoking defects.}

\begin{lstlisting}[style=InspectionPayload]
Prediction: normal  |  Confidence: 0.85  |  Observer review status: support
Detector resolution: resolved  |  Evidence needed: none  |  Center xy: [0.28, 0.52]
\end{lstlisting}
\end{InspectionPrompt}

\begin{InspectionPrompt}{B}{First visual inspection ($t=2$) /
Decision Policy output}
\CaseRecord{\textbf{Policy decision.}\enspace
The Judge proposes \texttt{normal} and requests no further
evidence. Since the initial detection set is empty, acceptance
of this prediction requires local review. The policy requests focused
inspection of the line identified by the Judge.}

\begin{lstlisting}[style=InspectionPayload]
Action: retry  |  Prediction: null  |  Reason: outside_prediction_set_requires_local_review
\end{lstlisting}
\end{InspectionPrompt}

\begin{InspectionPrompt}[phantom={\hypertarget{s5-focused-rules}{}}]{B}%
{Focused inspection setup ($t=2$ to $t=3$) / Adjustor output}

\CaseRecord{\textbf{Crop selection.}\enspace
The local Adjustor uses the center $[0.28,\,0.52]$ supplied by
the Judge. This places the enlarged crop on the faint line
discussed in the first caption.}

\CaseRecord{\textbf{Instruction to the Observer.}}
\begin{lstlisting}[style=InspectionPayload]
Reinspect the specified region and compare visible defect morphology with a benign explanation.
\end{lstlisting}

\CaseRecord{\textbf{Instruction to the Judge.}}
\begin{lstlisting}[style=InspectionPayload]
Independently assess each revised caption against the full image and crop.
\end{lstlisting}

\CaseRecord{\textbf{Review focus.}\enspace
The additional instructions direct the Observer to revisit the
earlier findings about the line and the hotspot. The Judge is
asked to identify which new observation resolves or sustains the
previous conflict.}
\end{InspectionPrompt}

\begin{InspectionPrompt}{B}{Focused visual inspection ($t=3$) /
Observer prompt and output}

\CaseRecord{\textbf{Observer prompt.}\enspace
The Observer examines the original image, its per-image normalized
MuSc heatmap, and the enlarged crop centered at $[0.28,\,0.52]$.
The Adjustor supplies the outstanding findings from the first
inspection.}

\begin{lstlisting}[style=InspectionPayload]
Observer: report localized visual evidence only.
Compare the hotspot with the original texture, describe evidence for and against the detector signal, and explain ambiguity.
Return only JSON
{
  "captions": ["localized observation"],
  "conflict_review": "visible agreement/disagreement with the detector",
  "confidence": 0.0
}.

Adjust instructions:
[
  {outstanding_issues},
  [
    "Reinspect the specified region and compare visible defect morphology with a benign explanation.",
    "Resolve this point using visible evidence: {first_inspection_conflict_reason}",
    "Resolve this point using visible evidence: Judge independent visual basis (resolved): {first_inspection_visual_basis}"
  ]
]
\end{lstlisting}

\CaseRecord{\textbf{Observer output: revised caption.}\enspace
Localized vertical striations dominate the surface; the central
faint linear feature at approximately [0.28, 0.52] shows no
abrupt termination, width change, or shadowing---its intensity
fades gradually and aligns with neighboring grinding marks.
Illumination gradient (brighter left, darker right) correlates
with heatmap intensity variation: warmer colors in right-lower
region match lower original pixel values, not structural
discontinuity.}

\begin{lstlisting}[style=InspectionPayload]
Confidence: 0.92
\end{lstlisting}
\end{InspectionPrompt}

\begin{InspectionPrompt}{B}{Focused visual inspection ($t=3$) /
Judge prompt and output}

\CaseRecord{\textbf{Judge prompt.}\enspace
The Judge reviews the revised Observer caption against the
original image and the enlarged crop.}

\begin{lstlisting}[style=InspectionPayload]
Judge: independently determine normal, abnormal or uncertain from the images.
Check every Observer caption and separately check its conflict review against the images.
Explain any detector override with specific visible evidence.
Provide a full-original normalized center for any localizable disputed region, including when you disagree with the detector.
Return JSON:
{
  "prediction": "normal|abnormal|uncertain",
  "confidence": 0.0,
  "checks": [
    {
      "index": 0,
      "status": "support|contradict|unresolved",
      "reason": "..."
    }
  ],
  "observer_review_status": "support|contradict|unresolved",
  "conflict_reason": "why the Observer explanation is or is not supported",
  "detector_resolution": "resolved|unresolved",
  "visual_basis": "specific visible finding, location, and why it resolves or leaves open the detector signal",
  "evidence_needed": "none|crop|new_acquisition",
  "center_xy": [0.5, 0.5]
}.
Use null center if unlocalizable.
Judge the Observer explanation separately from whether YOU can resolve the detector evidence.
Resolved requires concrete visible evidence for your own prediction, including a visible benign explanation for a normal release.
Required caption indices: [0].

Adjust instructions:
[
  {outstanding_issues},
  [
    "Independently assess each revised caption against the full image and crop.",
    "Explain which new observation resolves or sustains the previous conflict: {first_inspection_conflict_reason}"
  ]
]
\end{lstlisting}

\CaseRecord{\textbf{Judge output: check on the revised caption
(\texttt{support}).}\enspace
The observer correctly identifies the central faint linear
feature at [0.28, 0.52] as a continuous grinding striation---not
a crack---based on gradual intensity fade, consistent
orientation/width with neighboring lines, and absence of abrupt
termination, shadowing, or width change. This matches visual
evidence in the original and enlarged ROI: all vertical
striations are uninterrupted across the field; no differential
edge sharpness or depth cues (e.g., cast shadow, step-edge) are
present. Illumination gradient
(left$\rightarrow$right bright$\rightarrow$dark) explains the
heatmap's warmer (higher anomaly score) right-lower region,
which corresponds to lower pixel values in the original---not
structural discontinuity.}

\CaseRecord{\textbf{Judge output: visual basis, excerpt.}\enspace
In the original image (and enlarged ROI), the line at normalized
center [0.28, 0.52] is a faint, vertically oriented striation
that smoothly blends into adjacent lines without termination,
branching, or contrast inversion. Its intensity decays gradually
along its length---unlike cracks, which show abrupt brightness
changes, localized shadowing, or edge discontinuities.}

\begin{lstlisting}[style=InspectionPayload]
Prediction: normal  |  Confidence: 0.95  |  Observer review status: support
Detector resolution: resolved  |  Evidence needed: none  |  Center xy: [0.28, 0.52]
\end{lstlisting}
\end{InspectionPrompt}

\begin{InspectionPrompt}{B}{Focused visual inspection ($t=3$) /
Decision Policy output}
\CaseRecord{\textbf{Final decision.}\enspace
The enlarged crop supplies the local review requested at $t=2$.
The Judge reports that the suspected line remains continuous
with the surrounding grinding marks. The policy accepts the
second \texttt{normal} proposal.}

\begin{lstlisting}[style=InspectionPayload]
Status: accepted_decision  |  Action: accept  |  Prediction: normal  |  Reason: supported_judgment
\end{lstlisting}
\end{InspectionPrompt}

\subsection{Case C. Abstention when a proposed override lacks local evidence}

  \textbf{Sample.}\enspace
  MTD/color/task\_05/test/MT\_Crack/exp1\_num\_265613.png%
\begin{InspectionPrompt}{C}{Calibrated Claim Triage ($t=1$) /
Decision Policy output}
\CaseRecord{\textbf{Policy decision.}\enspace
The base detector predicts \texttt{abnormal}. The detection set
contains only \texttt{abnormal}, but the claim does not pass the
initial acceptance gate. The policy proceeds to visual inspection.}

\begin{lstlisting}[style=InspectionPayload]
Action: verify  |  Tool: musc  |  Result action: escalate
\end{lstlisting}
\end{InspectionPrompt}

\begin{InspectionPrompt}{C}{First visual inspection ($t=2$) /
Observer prompt and output}

\CaseRecord{\textbf{Observer prompt.}\enspace
The Observer examines the original image and its per-image
normalized MuSc heatmap.}

\begin{lstlisting}[style=InspectionPayload]
Observer: report localized visual evidence only.
Compare the hotspot with the original texture, describe evidence for and against the detector signal, and explain ambiguity.
Return only JSON
{
  "captions": ["localized observation"],
  "conflict_review": "visible agreement/disagreement with the detector",
  "confidence": 0.0
}.
\end{lstlisting}

\CaseRecord{\textbf{Observer output: caption 1.}\enspace
Localized vertical striations across the entire field, consistent
with post-sintering grinding marks; no discontinuities, pits, or
edge breaks visible in the original grayscale image.}

\CaseRecord{\textbf{Observer output: caption 2.}\enspace
Heatmap shows high-intensity (red/yellow) regions clustered
centrally and along left/right margins, but these correspond
to areas of higher gradient in the original texture---not to
structural defects; the striation pattern remains continuous
beneath the heatmap overlay.}

\begin{lstlisting}[style=InspectionPayload]
Conflict review: visible disagreement with the detector  |  Confidence: 0.32
\end{lstlisting}
\end{InspectionPrompt}

\begin{InspectionPrompt}{C}{First visual inspection ($t=2$) /
Judge prompt and output}

\CaseRecord{\textbf{Judge prompt.}\enspace
The Judge checks both Observer captions and reviews the proposed
explanation for the disagreement with the detector.}

\begin{lstlisting}[style=InspectionPayload]
Judge: independently determine normal, abnormal or uncertain from the images.
Check every Observer caption and separately check its conflict review against the images.
Explain any detector override with specific visible evidence.
Provide a full-original normalized center for any localizable disputed region, including when you disagree with the detector.
Return JSON:
{
  "prediction": "normal|abnormal|uncertain",
  "confidence": 0.0,
  "checks": [
    {
      "index": 0,
      "status": "support|contradict|unresolved",
      "reason": "..."
    }
  ],
  "observer_review_status": "support|contradict|unresolved",
  "conflict_reason": "why the Observer explanation is or is not supported",
  "detector_resolution": "resolved|unresolved",
  "visual_basis": "specific visible finding, location, and why it resolves or leaves open the detector signal",
  "evidence_needed": "none|crop|new_acquisition",
  "center_xy": [0.5, 0.5]
}.
Use null center if unlocalizable.
Judge the Observer explanation separately from whether YOU can resolve the detector evidence.
Resolved requires concrete visible evidence for your own prediction, including a visible benign explanation for a normal release.
Required caption indices: [0, 1].
\end{lstlisting}

\CaseRecord{\textbf{Judge output: check on caption 1
(\texttt{support}).}\enspace
The grayscale image shows uniform, parallel vertical striations
across the entire tile surface with no interruptions,
irregularities, or edge discontinuities. These are consistent
with post-sintering grinding marks as described; no pits, cracks,
or missing material are visible along the tile outline or
interior.}

\CaseRecord{\textbf{Judge output: check on caption 2
(\texttt{support}).}\enspace
The heatmap (red/yellow = high anomaly score) highlights central
and marginal regions, but overlay inspection confirms these
align with steeper intensity gradients in the underlying
striation pattern---e.g., slight variations in striation
density or local contrast due to lighting/angle---not structural
breaks. The striations remain visually continuous beneath the
heatmap, confirming the observer's interpretation that the signal
is texture-gradient--driven, not defect-driven.}

\CaseRecord{\textbf{Judge output: visual basis, excerpt.}\enspace
In the original grayscale image (left), vertical striations run
continuously from top to bottom and left to right without
interruption, branching, or termination---hallmarks of grinding,
not cracking. Edge integrity is intact: no chipping or missing
material at perimeter.}

\begin{lstlisting}[style=InspectionPayload]
Prediction: normal  |  Confidence: 0.92  |  Observer review status: support
Detector resolution: resolved  |  Evidence needed: none  |  Center xy: null
\end{lstlisting}
\end{InspectionPrompt}

\begin{InspectionPrompt}{C}{First visual inspection ($t=2$) /
Decision Policy output}

\CaseRecord{\textbf{Final decision.}\enspace
The Judge proposed \texttt{normal} with confidence $0.92$ and
marked the detector signal as \texttt{resolved}. Accepting this
proposal would reverse the initial \texttt{abnormal} singleton
and required targeted local evidence. The MuSc heatmap had
already been reviewed. The Judge returned \texttt{center\_xy: null},
so a focused crop could not be constructed. The planner then
found no testable intervention--control pair. With the proposed
override unsupported and no eligible inspection action remaining,
the policy abstained at $t=2$.}

\begin{lstlisting}[style=InspectionPayload]
Status: abstained  |  Action: abstain  |  Prediction: null
Reasons: detector_override_requires_local_review, outside_prediction_set_requires_local_review
\end{lstlisting}
\end{InspectionPrompt}

\clearpage
\endgroup
\twocolumn
\clearpage
